%% file: main_V6.tex
\ifdefined\pdfoutput\pdfoutput=1\fi
\documentclass[11pt]{article}

\usepackage[margin=2.5cm]{geometry}
\usepackage{amsmath}
\usepackage{newtxtext,newtxmath}
\usepackage{graphicx}
\usepackage{booktabs}
\usepackage{array}
\usepackage{multirow}
\usepackage{longtable}
\usepackage{xspace}
\usepackage{xcolor}
\usepackage[numbers,sort&compress]{natbib}

\usepackage{float}
\usepackage[font=small]{caption}
\usepackage{pifont}
\usepackage[colorlinks=true,linkcolor=black,citecolor=black,urlcolor=black]{hyperref}
\usepackage{setspace}
\newcommand{\bench}{SMF-Bench\xspace}

\newcommand{\appref}[1]{\hyperref[#1]{Appendix~\ref*{#1}}}

\hypersetup{pdftitle={SMF-Bench: Measuring and Closing the Knowledge Gaps of Large Language Models in Sheet Metal Forming},pdfauthor={Zahra Sadeghi, Danish Tiro Galebotswe, Naichen Shi, Jian Cao, Ping Guo}}

\begin{document}

\begin{center}
{\LARGE\bfseries SMF-Bench: Measuring and Closing the Knowledge Gaps of Large Language Models in Sheet Metal Forming\par}
\vspace{1\baselineskip}
{\fontsize{11pt}{12pt}\selectfont
Zahra Sadeghi\textsuperscript{a,b}, Danish Tiro Galebotswe\textsuperscript{a}, Naichen Shi\textsuperscript{a,c}, Jian Cao\textsuperscript{a}, Ping Guo\textsuperscript{a,*}}

\vspace{1\baselineskip}

\textit{\textsuperscript{a}Department of Mechanical Engineering, Northwestern University, 2145 Sheridan Road, Evanston, IL 60208, USA}

\textit{\textsuperscript{b}Theoretical and Applied Mechanics Graduate Program, Northwestern University, 2145 Sheridan Road, Evanston, IL 60208, USA}

\textit{\textsuperscript{c}Department of Industrial Engineering and Management Sciences, Northwestern University, 2145 Sheridan Road, Evanston, IL 60208, USA}
\end{center}
{\renewcommand{\thefootnote}{}\footnotetext{\textsuperscript{*}Corresponding author: ping.guo@northwestern.edu}}
\vspace{1\baselineskip}
    
\noindent

\input{sections_v6/abstract}


\input{sections_v6/introduction}

\input{sections_v6/results}
\input{sections_v6/analysis}

\input{sections_v6/conclusion}

\section*{Data availability}\phantomsection\label{sec:data}
\bench (questions, answer keys and page-cited evidence), the OKF pages, the scripts to rebuild the RAG and CR-RAG indexes, the list of references added by the gap-filling workflow, and the ten case-study tasks with their answer keys and scoring rules are available at \url{https://github.com/aiml-nu/SMF-Bench-dataset}~\citep{smfbench2026dataset}. Source documents are not redistributed; each item cites its source and page.

\section*{CRediT authorship contribution statement}
Zahra Sadeghi: Conceptualization, Methodology, Software, Data curation, Investigation, Formal analysis, Visualization, Writing (original draft). Danish Tiro Galebotswe: Validation (independent checks of the questions, the LLM judge and the case-study answer keys), Writing (review and editing). Naichen Shi: Conceptualization, Writing (review and editing). Jian Cao: Supervision, Writing (review and editing). Ping Guo: Conceptualization, Supervision, Funding acquisition, Writing (review and editing).

\section*{Declaration of competing interest}
The authors declare that they have no known competing financial interests or personal relationships that could have appeared to influence the work reported in this paper.

\section*{Declaration of generative AI and AI-assisted technologies in the manuscript preparation process}
AI models were part of the research method: they wrote and checked the benchmark questions and the case-study tasks and answer keys, built the knowledge base and labeled its passages, graded the answers, checked whether the retrieved text was sufficient and searched for new documents, as described in \autoref{sec:methods}. During the preparation of this manuscript, the authors used Claude Code (Anthropic) to help with data analysis scripts and with drafting and editing the text. After using this tool, the authors reviewed and edited the content as needed and take full responsibility for the content of the publication.

\section*{Acknowledgments}
The authors would like to acknowledge support from the U.S. National Science Foundation Engineering Research Center for Hybrid Autonomous Manufacturing Moving from Evolution to Revolution (ERC-HAMMER) under Award Number EEC-2133630. We also thank Yahya Adil for his help in collecting the source documents of the corpus. 

\bibliographystyle{unsrtnat}
\bibliography{references_v6}

\appendix
\makeatletter\@addtoreset{figure}{section}\@addtoreset{table}{section}\makeatother
\setcounter{figure}{0}\setcounter{table}{0}
\renewcommand{\thefigure}{\thesection.\arabic{figure}}\renewcommand{\thetable}{\thesection.\arabic{table}}
\renewcommand{\theHfigure}{\thesection.\arabic{figure}}\renewcommand{\theHtable}{\thesection.\arabic{table}}
\section*{Appendices}
The appendices give material for readers who want to reproduce or check the work. \appref{app:methods} describes the methods, \appref{app:full} gives the results of every model on every level, with CR-RAG and the case studies, and \appref{app:cases} the tasks and answer keys of the ten case studies.

\input{sections_v6/methods}

\section{Full results}
\label{app:full}

\begin{figure}[H]
\centering
\includegraphics[width=\linewidth]{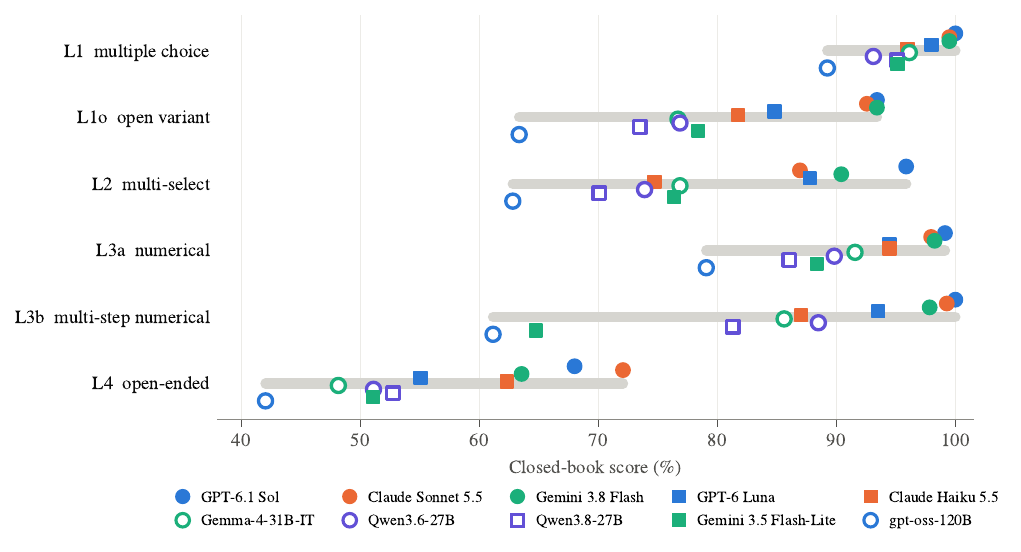}
\caption{Closed-book score of every model on every level. Each marker is one model (legend); filled markers are proprietary and hollow markers open-weight models. The gray bar spans the range of the ten models.}
\label{fig:levels}
\end{figure}

This appendix gives the complete results behind the main text. \autoref{tab:supp_full} lists, for every model, the score on each of the six levels, the major-error rate and the overall score, closed-book and with each form of added knowledge (OKF, RAG, hybrid and CR-RAG), and \autoref{fig:levels} shows the closed-book scores level by level. \autoref{tab:newrag} compares plain RAG with CR-RAG, and \autoref{tab:case10} gives the case-study results of every model.

\input{tables_v6/supp_full}

\input{tables_v6/newrag}

\input{tables_v6/case10}

\input{sections_v6/appendix_cases}

\end{document}

%% file: sections_v6/abstract.tex
\begin{abstract}
Large language models (LLMs) are increasingly asked for the domain knowledge that manufacturing process planning requires, yet how much of this knowledge they hold, and how reliably they apply it, has not been measured. We address this question for sheet metal forming, where a wrong blank size, number of draws or die radius leads to torn parts and damaged tools. We introduce \bench{}, the first LLM knowledge benchmark for sheet metal forming, with 2,839 questions that are each traced to a page of their source, and use it to assess ten proprietary and open-weight LLMs. The models recall facts well but are much less reliable when they explain a mechanism or judge a process choice. Their reliability improves substantially when the relevant documents are supplied with the question, which also allows locally run open-weight models to approach proprietary ones. Benchmark scores predict performance on process-planning tasks, and the pattern of failures shows where knowledge is missing. The benchmark thus allows an LLM to be assessed and improved before the model is trusted with knowledge-intensive forming decisions.
\end{abstract}

%% file: sections_v6/introduction.tex
\section{Introduction}
\label{sec:intro}

Sheet metal forming (SMF) turns flat sheet into many of the structural and visible parts of cars, appliances, aircraft and packaging, through processes such as deep drawing, bending, roll forming, stamping, spinning and hydroforming. Planning an SMF process is knowledge-intensive. The engineer chooses the blank, the number and sequence of operations, the blank holder force, the tool radii and the lubrication, and has to foresee tearing, wrinkling, springback and other defects before the first tryout. This knowledge is spread over textbooks, research papers, standards, supplier manuals, internal documents and the experience of senior engineers \cite{banabic2010sheet}, and much of it holds only for specific materials, processes and conditions. SMF is therefore a representative case of a knowledge-intensive manufacturing process, in which good decisions depend on combining many pieces of domain knowledge from many sources.

Large language models (LLMs) are increasingly used to make such knowledge accessible in manufacturing \cite{li2026llm_mfg,ma2025llm_retro,chen2026llm_smart,zhao2025ifm}. Current applications are of three types: (1) assistants that answer questions and plan processes from domain knowledge \cite{chen2026kg_steel,huang2026knowledge_service,zhou2026kg_hybrid_rag}; (2) agents that connect the model to tools and machines \cite{ren2025agentic,lee2026imchat,jadhav2025llm3dprint,welbeck2026dfm}, including our earlier system that plans the bending sequence of sheet-metal parts from their drawings \cite{sadeghi2026smartsheetsmith}; and (3) fine-tuned models that predict process outcomes \cite{pak2025additivellm}. All three rest on the domain knowledge that the model holds or is given, yet each system is evaluated on its own tasks, so its failures cannot be traced to missing knowledge. This paper addresses that knowledge directly. Taking SMF as a representative case, we measure what current LLMs know and where they fail, compare ways of supplying the knowledge they lack, and show how the measured gaps can guide what to add.

LLM benchmarks now exist for chemistry \cite{mirza2025chembench}, materials science \cite{zaki2024mascqa,cheung2025msqa} and manufacturing topics such as additive manufacturing \cite{eslaminia2025fdm}, machining process planning \cite{hoang2025arkness}, manufacturing safety \cite{singh2026safety}, engineering documentation \cite{doris2025designqa}, equipment failure modes \cite{constantinides2025failuresensoriq} and general manufacturing questions \cite{li2026manurag} (\autoref{tab:bench_compare}). They show how much a model knows, but most only produce numerical scores. An open answer is usually graded for correctness on a single scale or by word overlap with a reference, so an incomplete answer is not separated from one that would mislead an engineer. Furthermore, a question is seldom traced beyond its source document or tagged by area, so a failure cannot be assigned to the knowledge that is missing. Where added knowledge is tested, it is usually in one form, which shows that knowledge helps but not which form to use or what to add next.

\bench{} (\autoref{sec:glance}) is built to answer these questions. Sheet metal forming suits the purpose because its rules are conditional: a limiting drawing ratio for a first draw of mild steel does not hold for aluminum or for a redraw, so recalling a fact is not enough. The benchmark differs from earlier ones in three ways (\autoref{tab:bench_compare}). (1) It grades each open answer for the key points it covers and, separately, for major errors, so an incomplete answer is distinguished from a misleading one. (2) It traces every question to a page of its source and tags it by topic and process, so a failure points to an area of knowledge. (3) It compares several forms of added knowledge on one corpus and uses the tagged failures to search for what is missing. We also ask each model to plan the forming of complete parts, to test whether its benchmark score carries over to an engineering task. \bench{} is also the first LLM knowledge benchmark for sheet metal forming.

\input{tables_v6/bench_compare_v2}

\begin{figure}[H]
\centering
\includegraphics[width=\linewidth]{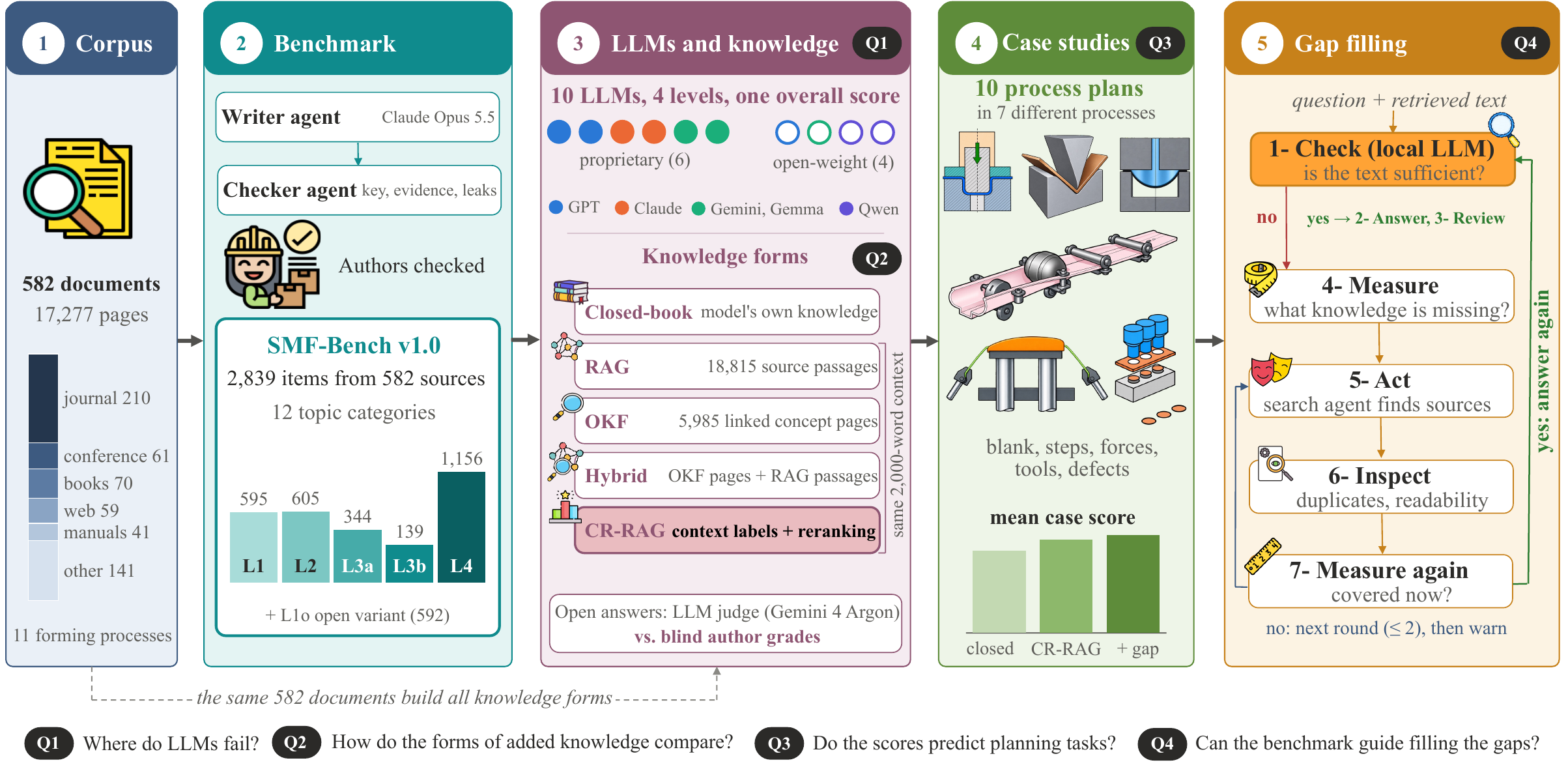}
\caption{Overview of the study. (1) A corpus of 582 sheet metal forming (SMF) documents is (2) turned into \bench{}, 2,839 source-grounded questions at four levels. (3) Ten LLMs answer closed-book or with knowledge from the same corpus (RAG, OKF, hybrid, CR-RAG). (4) Ten process-planning case studies test whether the benchmark results carry over to engineering tasks. (5) The agentic gap-filling workflow checks whether the retrieved text is sufficient and adds new references for weak areas.}
\label{fig:overview}
\end{figure}

Making an LLM useful for SMF takes three steps. The first is to measure what a model knows by itself: tested closed-book without additional documents, it shows how much SMF knowledge it holds and in which topics it fails. The second is to supply additional domain knowledge. Because much SMF knowledge is proprietary to the organization that holds it, such as a manufacturer, a research laboratory, or a university, and should not leave the organization, we give the knowledge to the model when it answers, from a local knowledge base: as retrieved source passages (retrieval-augmented generation, RAG \cite{lewis2020rag}), as a structured knowledge base of linked concept pages in the Open Knowledge Format (OKF \cite{google2026okf}), or as both (hybrid). We also test an improved retrieval, contextual and reranked RAG (CR-RAG): before the search, each passage is labeled with the document and section it comes from, and after the search the retrieved passages are reordered so that the most relevant come first \cite{anthropic2024contextual,nogueira2019passage}. These forms work with open-weight models on local hardware.
The third step is to check that the result holds in practice: process-planning tasks test whether the measured scores carry over to engineering work. Each step raises one research question. A fourth question concerns a further use of the benchmark. The tagged failures show where the documents themselves lack knowledge, and we test whether they can guide a search for new documents, together with a check that withholds an answer that the retrieved text cannot support \cite{joren2025sufficient}. Figure~\ref{fig:overview} gives an overview of the study, from the source documents to the case studies and the gap-filling workflow, and marks where each of the four questions below is addressed.

\textbf{Q1. How well do current LLMs command the domain knowledge of a knowledge-intensive manufacturing process, and where do they fail?} Taking SMF as a representative case, we test ten proprietary and open-weight LLMs closed-book on \bench{} and locate their failures by level, topic and type of error, including major errors.

\textbf{Q2. How much does giving a model the relevant documents help, and in which form should they be given?} We give all ten models the same corpus as retrieved passages (RAG), as a structured knowledge base (OKF) or as both, with the same amount of text, and test an improved retrieval (CR-RAG) aimed at major errors.

\textbf{Q3. Do benchmark scores predict performance on realistic SMF tasks?} We score process plans for ten parts, such as a deep-drawn cup, a roll-formed channel and a hydroformed tube, which cover seven of the benchmark's eleven forming processes, and compare each model's case score with its benchmark score.

\textbf{Q4. Can the benchmark also guide how to fill missing knowledge?} As a first test, we use the tagged failures to guide a search for new documents, and we add a check that withholds answers that the retrieved text cannot support.

\bench{}, its tools and the case studies are released (see \hyperref[sec:data]{Data availability}).

%% file: tables_v6/bench_compare_v2.tex
\begin{table}[t]
\centering
\caption{ \bench{} compared with LLM benchmarks for science and manufacturing, by the three ways in which \bench{} differs and by whether a benchmark is tested on engineering tasks. Source traced to: the level at which the source of each question is given.}
\label{tab:bench_compare}
\scriptsize
\setlength{\tabcolsep}{5pt}
\renewcommand{\arraystretch}{1.15}
\newcolumntype{L}[1]{>{\raggedright\arraybackslash}p{#1}}
\begin{tabular}{@{}L{2.6cm}cL{1.7cm}L{1.6cm}L{1.9cm}L{2.6cm}L{1.6cm}@{}}
\toprule
 & & (1) Grading & \multicolumn{2}{c}{(2) Traceability} & (3) Added knowledge & \\
\cmidrule(lr){3-3}\cmidrule(lr){4-5}\cmidrule(lr){6-6}
Benchmark (domain) & Questions & Major errors graded separately & Source traced to & Tags & Forms compared & Engineering tasks \\
\midrule
ChemBench \cite{mirza2025chembench} \newline \textit{Chemistry} & 2,788 & -- & document & topic & 1 & -- \\
MaScQA \cite{zaki2024mascqa} \newline \textit{Materials} & 650 & -- & document & topic & -- & -- \\
MSQA \cite{cheung2025msqa} \newline \textit{Materials} & 1,757 & -- & document & subfield & 1 & -- \\
FDM-Bench \cite{eslaminia2025fdm} \newline \textit{Additive mfg.} & 105$^{a}$ & -- & -- & -- & -- & partly \\
ARKNESS \cite{hoang2025arkness} \newline \textit{Machining} & 155$^{b}$ & -- & -- & -- & 1 & -- \\
Safety chatbot \cite{singh2026safety} \newline \textit{Mfg.\ safety} & 153 & -- & not stated & -- & 1 & -- \\
ManuRAG \cite{li2026manurag} \newline \textit{Manufacturing} & 1,515 & -- & document & -- & 1 & -- \\
DesignQA \cite{doris2025designqa} \newline \textit{Eng.\ documents} & 1,451 & -- & rule & -- & 2 & partly \\
FailureSensorIQ \cite{constantinides2025failuresensoriq} \newline \textit{Cond.\ monitoring} & 8,296 & -- & -- & equipment type & 1 & partly \\
\midrule
\textbf{\bench{}} \newline \textit{\textbf{Sheet metal forming}} & \textbf{2,839} & \textbf{yes} & \textbf{page} & \textbf{topic and process} & \textbf{3 (RAG, OKF, hybrid), plus CR-RAG and gap filling} & \textbf{10 case studies} \\
\bottomrule
\end{tabular}

\smallskip
\parbox{\linewidth}{\scriptsize RAG: retrieval-augmented generation. OKF: Open Knowledge Format. CR-RAG: contextual and reranked RAG. Hybrid: RAG and OKF combined. --: none. $^{a}$\,Plus 16 complete G-code files of real prints, classified for anomalies. $^{b}$\,As stated in the abstract; the counts in the paper add up to 259.}
\end{table}

%% file: sections_v6/results.tex
\section{Results}\label{sec:results}

\subsection{SMF-Bench at a glance}\label{sec:glance}

\autoref{fig:overview} shows the study from the source documents to the case studies. A corpus of 582 SMF documents (\autoref{fig:overview}, panel~1), including books, journal and conference papers, manuals and technical articles published between 1949 and 2026, is the basis of the benchmark. From these documents, AI agents wrote \bench{}, 2,839 questions at four levels (\autoref{fig:overview}, panel~2; \autoref{tab:dataset}; \appref{sec:construction}). L1 is multiple choice; its open variant L1o shows the same question without the options, so that the answer must be recalled rather than recognized. L2 is multiple select, and only the exact set of correct options counts. L3 contains numerical problems, either single-step (L3a) or multi-step with unit conversions (L3b), each scored within a tolerance. L4 asks the model to explain a mechanism or to evaluate a process choice. Each L4 answer is graded by the share of four expected key points it covers and by whether it contains a major error (\appref{sec:scoring}). A major error is a statement in the answer that is technically wrong and would change a process decision if followed, such as a wrong mechanism, the wrong direction of an effect, a wrong formula or a design rule applied outside its conditions. A missing key point is not an error; it lowers coverage. We report the share of answers that contain at least one major error separately from the score, because such an answer can lead to scrap parts or damaged tools. The six scores (L1, L1o, L2, L3a, L3b and L4) are averaged into an overall score. Every question is assigned one of 12 topic categories and tagged with the forming processes it concerns, out of 11 (\autoref{tab:dataset}); 36\% of the questions are general and carry no process tag. Each question also cites the page of its source that supports the answer. A separate agent checked every question against its source, and we manually checked 500 questions against their sources in two independent checks: 400 questions from 80 sources, of which 97\% were correct, and 100 further questions, of which 99\% were correct. Most of the errors were unclear wording rather than wrong keys.

Ten LLMs were tested (\autoref{fig:overview}, panel~3; \appref{sec:models}). Six are proprietary: GPT-6.1 Sol and GPT-6 Luna (OpenAI), Claude Sonnet 5.5 and Claude Haiku 5.5 (Anthropic), and Gemini 3.8 Flash and Gemini 3.5 Flash-Lite (Google). Four are open-weight: Gemma-4-31B-IT, Qwen3.6-27B, Qwen3.8-27B and gpt-oss-120B. Each answered closed-book and with knowledge from the same corpus in three forms: retrieved source passages (RAG), concept pages from a structured knowledge base (OKF) and both together (hybrid). A further condition, CR-RAG, is RAG with two changes to retrieval: each passage is labeled with its document and section, and the retrieved passages are reranked so that the most relevant come first. All conditions use the same 2,000-word context (\appref{sec:kb}). Every model received the same exam-style prompt, with default settings and a single run, so that only the knowledge given to the model changes between conditions. A score therefore reflects both what the model learned in training and how well it interprets the question. Open answers were graded by an LLM judge, Gemini 4 Argon, which is not one of the ten tested models. To check the judge, we graded 100 L4 answers ourselves, without knowing which model had written each answer or how the judge had graded it, and repeated the check independently on further answers. On key points, the judge agreed closely with both sets of human grades (quadratic-weighted Cohen's $\kappa = 0.82$ and $0.79$ \cite{cohen1968weighted}); on major errors, agreement was moderate to substantial ($\kappa = 0.50$ and $0.68$). We then asked every model to plan the forming of ten parts (\autoref{fig:overview}, panel~4): four deep-drawn parts and one part each for six other processes, from roll forming to tube hydroforming. Each plan is scored against an answer key, which tests whether the benchmark results carry over to a complete engineering task (\autoref{sec:case}). Finally, as a further use of the benchmark, an agentic gap-filling workflow (\autoref{fig:overview}, panel~5) checks whether the retrieved text is sufficient and adds new references for nine weak areas. It is tested on the 937 benchmark questions of these areas, each with its own source removed from the knowledge base, so that the answer must come from other documents (\autoref{sec:gapfill}). \appref{app:methods} describes how the benchmark was built and how the models were tested and scored in more detail.

\input{tables_v6/dataset}

\subsection{Key findings}\label{sec:findings}

This section gives the main findings of the study, one for each of the four research questions. They are drawn from the closed-book results (\autoref{tab:closed}), the results with added knowledge (\autoref{tab:aug}), the case studies (\autoref{sec:case}) and the gap-filling test (\autoref{sec:gapfill}). For each of the ten models, \autoref{tab:closed} lists the score on each of the six levels, the share of L4 answers with a major error and the overall score; \autoref{tab:aug} gives the overall score and the major-error rate with RAG, OKF, hybrid or CR-RAG.

\textbf{Q1. Current LLMs command most SMF facts, but fail at explaining and judging, especially in process topics.} Every model answers at least 89\% of the multiple-choice questions (L1) correctly. When the same questions are asked without the options (L1o), the scores fall by 14.7 points on average. The open-ended questions (L4), which ask a model to explain a mechanism or to judge a process choice, are the hardest level for every model (\autoref{fig:levels}), and about a third of these answers (34.7\%) contain a major error. The models score lower on process topics, such as formability and failure, than on materials topics, such as hardening and microstructure. Overall, the proprietary models score 11.2 points higher than the open-weight models (\autoref{tab:closed}).

\input{tables_v6/closed_book}

\textbf{Q2. Adding knowledge closes much of the gap, and retrieval of source passages works best.} With the same 2,000-word context, retrieved source passages (RAG) add 6.0 points to the mean overall score and concept pages (OKF) 4.0 points; combining the two (hybrid) is not significantly better than RAG (\autoref{tab:aug}). Because major errors are the answers most likely to mislead an engineer, we improved retrieval with CR-RAG: it is the best condition for all ten models and not only halves the share of L4 answers with a major error (34.7\% to 17.3\%), which makes the answers more reliable, but also raises the mean overall score from 81.9\% closed-book to 89.3\%. Open-weight models gain most and reach the level of proprietary models closed-book (86.3\% against 86.4\%). An open-weight model with CR-RAG can therefore be a realistic option to run locally on in-house documents, so that confidential knowledge does not leave the organization, provided the labeling step also runs locally.

\input{tables_v6/augmentation}

\textbf{Q3. The benchmark ranking carries over to process planning.} Closed-book, the ten models rank on ten process-planning cases almost as they rank on \bench{} (Spearman $\rho = 0.93$, where 1 means the same order; $p < 0.001$, meaning the agreement is very unlikely to be due to chance). Added knowledge carries over too: CR-RAG raises the mean case score from 76.7\% to 80.5\% and lowers the share of plans with a critical error from 23\% to 17\% (\autoref{sec:case}; \appref{sec:case_methods}).

\textbf{Q4. The benchmark points to missing knowledge and guides how to fill it.} In a first test, a search in the nine weakest areas added 873 open documents and cut the share of their uncovered questions from 24\% to 16\%, and a check held back most answers that the retrieved text could not support (\autoref{sec:gapfill}; \appref{sec:gap_methods}).

\subsection{Case studies: from questions to process plans}\label{sec:case}

Benchmark questions test one piece of knowledge at a time, whereas planning a forming process combines many: sizing the blank, choosing the number of operations, calculating loads, selecting tools and foreseeing defects. We therefore asked every model to plan ten parts in seven processes: four deep-drawn parts (an aluminum cup, a deep steel cup, a shallow stainless-steel cup and a drawn and ironed can body) and one part each for roll forming, flow forming (a tube), stretch forming, hydroforming (a tube), bending (air bending) and cutting (blanking and piercing). Each task gives the material, the dimensions and the equipment, and asks for a process plan with its calculations, the main defect risks and their remedies, and a final block of numbers (full tasks and answer keys in \appref{app:cases}). Each model answered each case three times under each condition. This section reports two conditions, closed-book and with CR-RAG, the best condition on the benchmark (\autoref{tab:case_main}); a third, with CR-RAG after gap filling, is reported in \autoref{sec:gapfill}.

A plan is scored in two equal parts: the share of its numerical decisions that fall within the accepted range of the answer key, such as the number of draws or passes, the forces, the tool dimensions and the press capacity, and the share of four expert key points that the judge finds in the plan. Plans that would scrap parts or break a tool, for example with too few draws or an underestimated force, are counted as critical errors, and technically wrong claims that would lead to a poor or unsafe plan as major errors. Every answer key was built from cited textbook, handbook and journal sources, with ranges that accept the common textbook methods. We set the rules for the keys, checked every key value, range and critical condition against the cited sources, and corrected them where needed (\appref{sec:case_methods}).

\input{tables_v6/case10_main}

\begin{figure}[H]
\centering
\includegraphics[width=\linewidth]{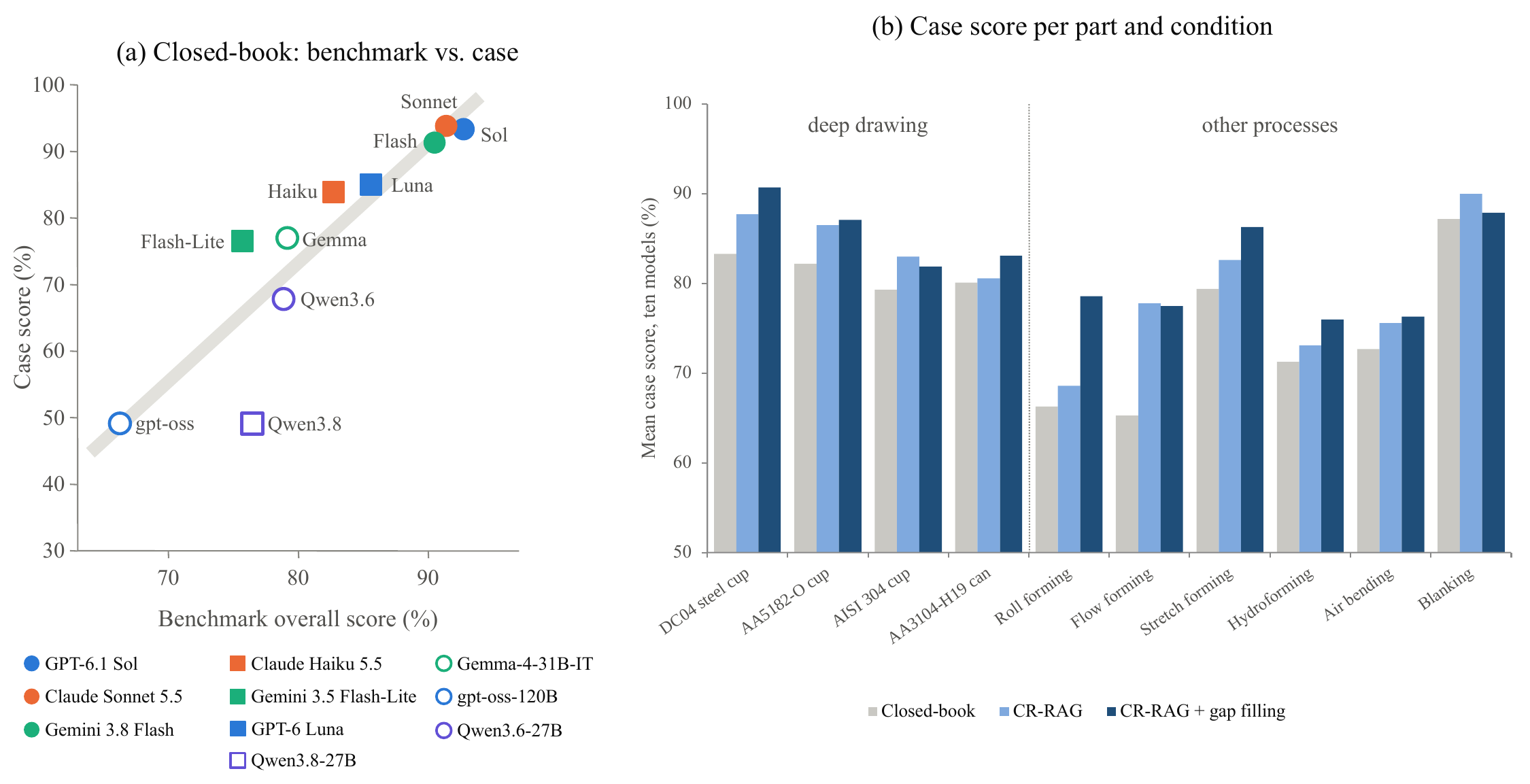}
\caption{Case studies. Case score: mean of the share of passed numerical checks and the key-point coverage. (a) Closed-book benchmark overall score against closed-book case score for the ten models (filled: proprietary; hollow: open-weight); the gray line is a linear fit. (b) Mean case score of the ten models for each part, closed-book, with CR-RAG, and with CR-RAG after gap filling  (Section~\ref{sec:gapfill}).}
\label{fig:case10}
\end{figure}

Without added knowledge, the models rank on the ten cases nearly as they do on \bench{} (Spearman $\rho = 0.93$, $p < 0.001$; \autoref{fig:case10}a), so a model that scores well on the benchmark also plans better. The three best models, GPT-6.1 Sol, Claude Sonnet 5.5 and Gemini 3.8 Flash, plan almost every part correctly, with case scores of 91 to 94\% (\autoref{tab:case_main}) and no more than one critical error in 30 plans. At the other end, gpt-oss-120B scores 49.1\%, and 60\% of its plans contain a critical error. Qwen3.8-27B scores lower than its benchmark result would suggest, mainly because its reasoning often reached the output limit before the plan was complete; these unfinished plans count as critical errors (\appref{sec:case_methods}).

With CR-RAG, nine of the ten models plan better, and their mean case score rises from 76.7\% to 80.5\% (\autoref{tab:case_main} and \autoref{fig:case10}b). The share of plans with a critical error falls from 23\% to 17\%, and the share with a major error from 43\% to 36\%. Gemma-4-31B-IT is the exception: its case score falls from 77.0\% to 73.8\%. The drop is not significant ($p = 0.14$) and comes mainly from three parts, where the model applied a rule or formula from the retrieved text outside its conditions, for example the drawing-ratio limit of the first draw to the redraw, or a plane-strain bursting formula to a tube. Only gpt-oss-120B keeps a major error in every plan in both conditions: its major errors, from wrong formulas to wrong design rules, persist even with the relevant text in the context. The open-weight models remain well behind on these tasks: with CR-RAG their mean case score is 66.9\%, against 87.3\% for the proprietary models closed-book, so the parity reached on the benchmark does not yet extend to complete process plans.

 In the closed-book plans, the models fail most often on the less common processes. Only 30\% of the 30 roll-forming plans give the right shaft diameter for the mill, which follows from a handbook rule, and only 37\% give the right edge strain for its forming passes. For flow forming, only 47\% of the plans choose correctly between the forward and the backward method. The benchmark shows the same weakness: process topics are where the models score lowest (\autoref{sec:failures}).

%% file: tables_v6/dataset.tex
\begin{table}[H]\centering\footnotesize
\caption{Composition of \bench{} v1.0. Each question has one topic category, so the categories sum to 2,839; a question can name several forming processes, so the process counts sum to more. Three L1 questions have no open variant (L1o).}
\label{tab:dataset}
\setlength{\tabcolsep}{4pt}
\begin{tabular}{lrlrlr}\toprule
Level & Items & Category & Items & Process & Items \\\midrule
L1 multiple choice & 595 & Process design \& simulation & 549 & Deep drawing \& stamping & 817 \\
L2 multi-select & 605 & Plasticity & 345 & Bending & 352 \\
L3a numerical & 344 & Formability \& failure & 324 & Cutting & 210 \\
L3b multi-step numerical & 139 & Hardening \& microstructure & 279 & Hot \& warm forming & 181 \\
L4 open mechanism & 583 & Testing \& characterization & 257 & Hand \& craft forming & 175 \\
L4 open evaluation & 573 & Tribology & 204 & Stretch forming & 136 \\
\cmidrule{1-2}
Total & 2,839 & Springback \& residual stress & 203 & Incremental forming & 102 \\
L1o (open variant of L1) & 592 & Tooling \& equipment & 190 & High-velocity forming & 64 \\
Documents in corpus & 582 & Rate \& temperature effects & 144 & Hydroforming \& rubber-pad & 63 \\
 & & Quality \& defects & 126 & Roll forming & 45 \\
 & & Economics \& sustainability & 119 & Spinning \& flow forming & 37 \\
 & & Safety & 99 & General (no single process) & 1,026 \\\bottomrule
\end{tabular}
\end{table}

%% file: tables_v6/closed_book.tex
\begin{table}[H]\centering\footnotesize
\caption{Closed-book results on SMF-Bench (\%). The first six models are proprietary, the last four open-weight. L1o: L1 stems without options, graded by the LLM judge. L4: mean key-point coverage. Level and overall scores: higher is better. Major-error rate: share of L4 answers with at least one major error; lower is better. Overall: mean of the six level scores. Each overall score is uncertain by $\pm$0.5 to $\pm$2.1 points (95\% confidence interval, resampled over source documents).}
\label{tab:closed}
\begin{tabular}{llrrrrrrrr}\toprule
\multirow{2}{*}{Model} & \multirow{2}{*}{Family} & \multicolumn{6}{c}{Level score (\%)} & \multicolumn{1}{r}{Major-error} & \multicolumn{1}{r}{Overall}\\\cmidrule(lr){3-8}
 & & L1 & L1o & L2 & L3a & L3b & L4 & \multicolumn{1}{r}{rate (\%)} & \multicolumn{1}{r}{score (\%)} \\\midrule
GPT-6.1 Sol & GPT & 100.0 & 93.4 & 95.9 & 99.1 & 100.0 & 68.0 & 4.8 & 92.7 \\
Claude Sonnet 5.5 & Claude & 99.5 & 92.6 & 86.9 & 98.0 & 99.3 & 72.1 & 21.5 & 91.4 \\
Gemini 3.8 Flash & Gemini & 99.5 & 93.4 & 90.4 & 98.3 & 97.8 & 63.5 & 15.4 & 90.5 \\
GPT-6 Luna & GPT & 98.0 & 84.8 & 87.8 & 94.5 & 93.5 & 55.1 & 14.5 & 85.6 \\
Claude Haiku 5.5 & Claude & 96.0 & 81.8 & 74.7 & 94.5 & 87.1 & 62.3 & 40.6 & 82.7 \\
Gemini 3.5 Flash-Lite & Gemini & 95.1 & 78.4 & 76.4 & 88.4 & 64.7 & 51.1 & 41.2 & 75.7 \\
\midrule
Gemma-4-31B-IT & Gemma & 96.1 & 76.7 & 76.9 & 91.6 & 85.6 & 48.2 & 33.4 & 79.2 \\
Qwen3.6-27B & Qwen & 93.1 & 76.9 & 73.9 & 89.8 & 88.5 & 51.1 & 54.1 & 78.9 \\
Qwen3.8-27B & Qwen & 95.1 & 73.5 & 70.1 & 86.0 & 81.3 & 52.7 & 40.8 & 76.5 \\
gpt-oss-120B & GPT & 89.2 & 63.3 & 62.8 & 79.1 & 61.2 & 42.0 & 80.9 & 66.3 \\
\bottomrule\end{tabular}\end{table}

%% file: tables_v6/augmentation.tex
\begin{table}[H]\centering\footnotesize
\caption{Effect of added knowledge on the ten models. Overall score: mean of the six level scores (\%); higher is better. Major-error rate: share of L4 answers that contain at least one major error (\%); lower is better. Closed-book: no added text. OKF: 2,000 words of concept pages. RAG: 2,000 words of source passages. Hybrid: 1,300 words of RAG and 700 words of OKF. CR-RAG: contextual and reranked RAG, 2,000 words. The best value in each row is in bold. }
\label{tab:aug}
\setlength{\tabcolsep}{4.5pt}
\begin{tabular}{lrrrrrrrrrr}\toprule
\multirow{2}{*}{Model} & \multicolumn{5}{c}{Overall score (\%), higher is better} & \multicolumn{5}{c}{Major-error rate (\%), lower is better}\\\cmidrule(lr){2-6}\cmidrule(lr){7-11}
 & Closed-book & OKF & RAG & Hybrid & CR-RAG & Closed-book & OKF & RAG & Hybrid & CR-RAG \\\midrule
GPT-6.1 Sol & 92.7 & 94.3 & 95.3 & 95.1 & \textbf{95.7} & 4.8 & 3.2 & 2.4 & 2.3 & \textbf{1.6} \\
Claude Sonnet 5.5 & 91.4 & 93.3 & 94.2 & 94.1 & \textbf{94.9} & 21.5 & 24.4 & 17.2 & 20.2 & \textbf{13.4} \\
Gemini 3.8 Flash & 90.5 & 92.5 & 93.4 & 93.3 & \textbf{94.4} & 15.4 & 8.5 & 5.7 & 6.1 & \textbf{4.8} \\
GPT-6 Luna & 85.6 & 88.4 & 90.6 & 89.7 & \textbf{91.7} & 14.5 & 11.1 & 7.9 & 8.0 & \textbf{5.7} \\
Claude Haiku 5.5 & 82.7 & 87.5 & 89.2 & 89.9 & \textbf{90.9} & 40.6 & 40.7 & 26.3 & 32.0 & \textbf{22.6} \\
Gemini 3.5 Flash-Lite & 75.7 & 76.4 & 78.2 & 79.5 & \textbf{80.1} & 41.2 & 25.1 & 16.6 & 18.7 & \textbf{13.6} \\
\midrule
Gemma-4-31B-IT & 79.2 & 80.4 & 83.7 & 82.9 & \textbf{85.2} & 33.4 & 23.5 & 16.3 & 17.9 & \textbf{12.9} \\
Qwen3.6-27B & 78.9 & 83.2 & 86.3 & 87.3 & \textbf{88.2} & 54.1 & 35.6 & 30.9 & 31.0 & \textbf{26.3} \\
Qwen3.8-27B & 76.5 & 86.4 & 89.2 & 90.1 & \textbf{91.0} & 40.8 & 24.7 & 19.5 & 18.7 & \textbf{14.2} \\
gpt-oss-120B & 66.3 & 76.6 & 78.9 & 79.8 & \textbf{80.8} & 80.9 & 69.7 & 66.1 & 63.1 & \textbf{57.6} \\
\midrule\textit{Mean, proprietary} & 86.4 & 88.7 & 90.2 & 90.3 & \textbf{91.3} & 23.0 & 18.8 & 12.7 & 14.6 & \textbf{10.3} \\
\textit{Mean, open-weight} & 75.2 & 81.6 & 84.5 & 85.0 & \textbf{86.3} & 52.3 & 38.3 & 33.2 & 32.7 & \textbf{27.8} \\
\textit{Mean, all} & 81.9 & 85.9 & 87.9 & 88.2 & \textbf{89.3} & 34.7 & 26.6 & 20.9 & 21.8 & \textbf{17.3} \\
\bottomrule\end{tabular}\end{table}

%% file: tables_v6/case10_main.tex
\begin{table}[H]\centering\footnotesize
\caption{Case studies: ten process plans per model, each answered three times per condition (30 answers). Case score: mean of the share of numerical checks passed and the key-point coverage (\%); higher is better. Critical-error rate: share of plans with a critical error, that is, a decision that would scrap a part or break a tool, or no readable final block (\%); lower is better. Major-error rate: share of plans with a major error (\%); lower is better. A plan cut off before its end counts as a critical error and cannot carry a major error, which lowers the major-error rate of Qwen3.8-27B. }
\label{tab:case_main}
\setlength{\tabcolsep}{6pt}
\begin{tabular}{lrrrrrr}\toprule
\multirow{2}{*}{Model} & \multicolumn{2}{c}{Case score (\%)} & \multicolumn{2}{c}{Critical-error rate (\%)} & \multicolumn{2}{c}{Major-error rate (\%)}\\\cmidrule(lr){2-3}\cmidrule(lr){4-5}\cmidrule(lr){6-7}
 & Closed-book & CR-RAG & Closed-book & CR-RAG & Closed-book & CR-RAG \\\midrule
GPT-6.1 Sol & 93.3 & 94.8 & 0 & 0 & 0 & 0 \\
Claude Sonnet 5.5 & 93.8 & 94.9 & 3 & 0 & 13 & 10 \\
Gemini 3.8 Flash & 91.3 & 92.9 & 0 & 0 & 7 & 0 \\
GPT-6 Luna & 85.0 & 88.3 & 10 & 3 & 20 & 10 \\
Claude Haiku 5.5 & 83.9 & 88.1 & 17 & 3 & 57 & 33 \\
Gemini 3.5 Flash-Lite & 76.5 & 78.4 & 30 & 17 & 60 & 47 \\
\midrule
Gemma-4-31B-IT & 77.0 & 73.8 & 17 & 23 & 37 & 47 \\
Qwen3.6-27B & 67.8 & 76.6 & 43 & 30 & 87 & 70 \\
Qwen3.8-27B & 49.1 & 60.8 & 53 & 33 & 50 & 43 \\
gpt-oss-120B & 49.1 & 56.4 & 60 & 60 & 100 & 100 \\
\midrule\textit{Mean, proprietary} & 87.3 & 89.6 & 10 & 4 & 26 & 17 \\
\textit{Mean, open-weight} & 60.8 & 66.9 & 43 & 37 & 68 & 65 \\
\textit{Mean, all} & 76.7 & 80.5 & 23 & 17 & 43 & 36 \\
\bottomrule\end{tabular}\end{table}

%% file: sections_v6/analysis.tex
\section{Detailed analysis and discussion}\label{sec:analysis}

\subsection{What models know and where they fail}\label{sec:failures}

\begin{figure}[H]
\centering
\includegraphics[width=\linewidth]{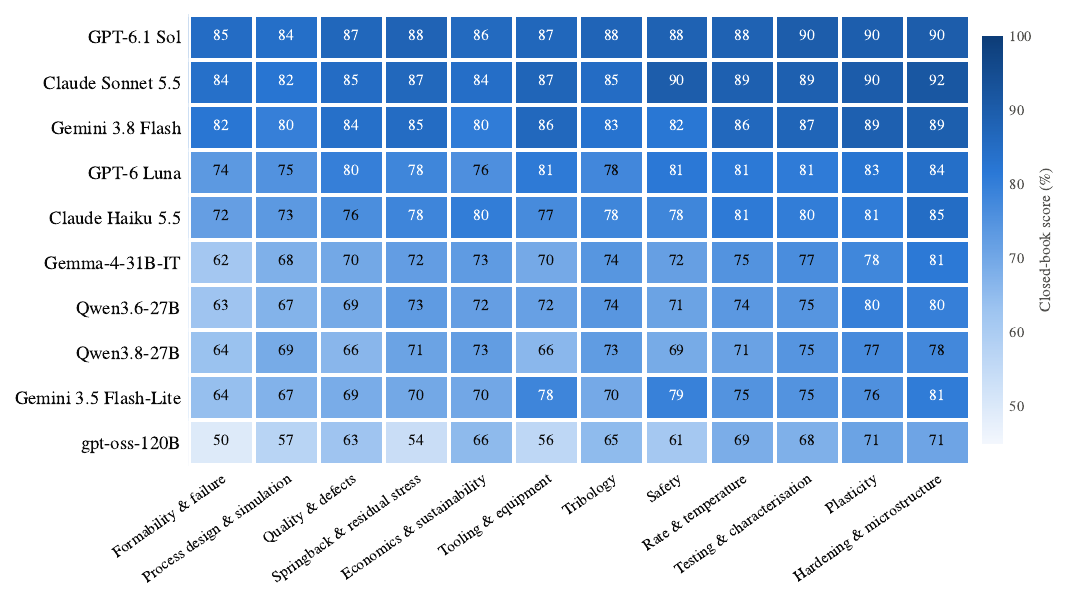}
\caption{Closed-book score by topic category (mean item score over all items of the category, \%). Darker blue means a higher score. Models are ordered by overall score and categories from the hardest (left) to the easiest (right) on average.}
\label{fig:category}
\end{figure}

 \autoref{fig:category} shows the closed-book score of every model on each of the 12 topic categories. Materials topics, such as hardening and microstructure, plasticity, and testing and characterization, are the easiest; one of them is the best category of every model. Process topics are the hardest. Seven of the ten models score lowest on formability and failure. The other three, which are also the three best models overall (GPT-6.1 Sol, Claude Sonnet 5.5 and Gemini 3.8 Flash), score lowest on process design and simulation. Formability and failure scores 69.9\% on average, against 83.0\% for hardening and microstructure. The gap between a model's best and worst category is larger for the weaker models, from 5.5 points for GPT-6.1 Sol to 21.6 points for gpt-oss-120B. This order is not an effect of the mix of levels in each category: formability and failure is also the hardest category within L1o and within L2 alone. The same process topics have the most L4 major errors, about 41\% of the answers against 30\% for hardening and microstructure. A likely reason is that process questions combine several pieces of knowledge, such as material behavior, tool geometry and process conditions, whereas many materials questions ask for one fact or relation.

\begin{figure}[H]
\centering
\includegraphics[width=\linewidth]{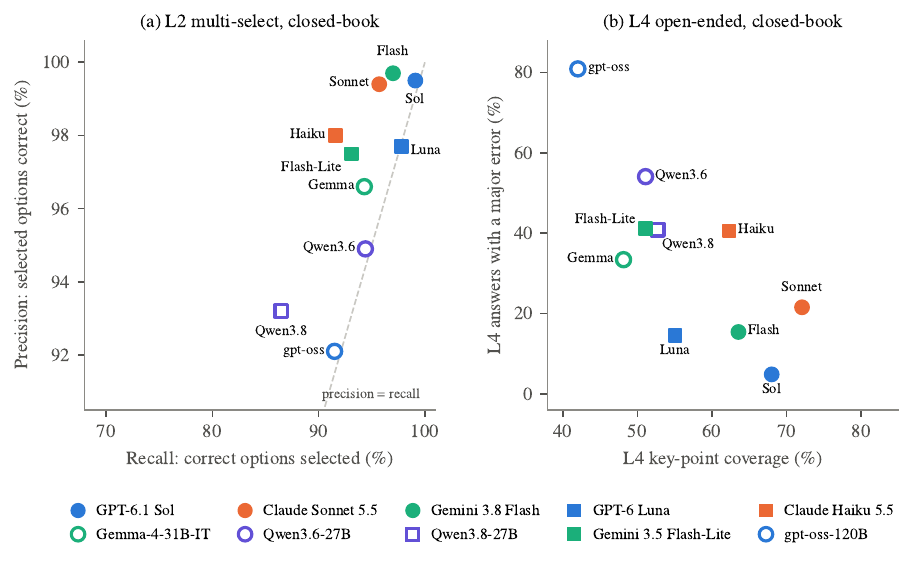}
\caption{(a) L2 precision against recall, closed-book: errors come from missed correct options (low recall) rather than from wrong selections. (b) L4 key-point coverage against the share of answers with a major error, closed-book; the best position is the lower right. Filled markers: proprietary models; hollow markers: open-weight models.}
\label{fig:errors}
\end{figure}

On the multiple-select questions (L2), the models seldom choose a wrong option: precision is between 92.1 and 99.7\% for every model. Recall is lower for eight of the ten models and ranges more widely, from 86.5 to 99.1\% (\autoref{fig:errors}a). In other words, a model more often misses a correct option, such as a second valid cause of a defect, than adds a wrong one. A missing item is hard to notice: an engineer who reads an incomplete list of causes may not look for the one that is missing.

 On L4, coverage and major errors do not always agree (\autoref{fig:errors}b). Claude Sonnet 5.5 has the highest coverage, but 21.5\% of its answers contain a major error, against 4.8\% for GPT-6.1 Sol with slightly lower coverage. Among the open-weight models, 33--81\% of the answers contain a major error. Coverage alone would hide the most serious mistakes, which is why we report both.

 Every model scores lower on L4 questions that ask it to evaluate a process choice, such as whether a blank holder force or die radius suits a part, than on questions that ask it to explain a mechanism (49.1\% against 64.0\% coverage on average). The difficulty labels, assigned before any model was tested, show the same picture: the mean score falls from 92.8\% on easy to 82.6\% on medium and 57.7\% on hard questions. These weak points are the tasks for which engineers would most likely ask an SMF assistant for help. They need it to predict where a part will split or wrinkle, to judge whether a process design will work, and to list all the causes of a defect and how to fix them.

\subsection{Forms of added knowledge}\label{sec:augmentation}

RAG, OKF and the hybrid are built from the same 582 documents and use the same 2,000-word context, so differences between them come from the form of the knowledge, not from the corpus or the amount of text (\autoref{tab:aug}; \appref{sec:kb}).

 RAG raises the overall score of all ten models, by 3.7 points on average for proprietary models and 9.3 points for open-weight models, so the gap between the two groups falls from 11.2 to 5.7 points. The gains are largest where recall and explanation are needed, on L1o and L4 coverage (11--12 points each), and close to zero on L3b, whose inputs are all given in the question (\autoref{tab:supp_full}). RAG also lowers the share of L4 answers with a major error for every model, from 34.7\% to 20.9\% on average.

OKF adds 4.0 points over closed-book, about two thirds of the gain from RAG, which adds another 2.0 points ($p<0.0001$). OKF matches RAG on single-step calculations but falls behind on L4, L2 and L1o: its pages summarize a fact but often lose the exact condition or number that a question asks for. The RAG context contains an eight-word run of the question's evidence quote for 62.9\% of prompts, the OKF context for only 11.7\%. Combining the two (hybrid) is not better than RAG ($p=0.13$). OKF still offers what a score does not measure: its pages can be read, checked and versioned by engineers, and 95\% of a sample of their statements were supported by the cited source pages.

With OKF, the L2 score of Gemini 3.5 Flash-Lite and Gemma-4-31B-IT dropped by 5.8 and 8.0 points, which shows that added knowledge can also hurt: with a context present, these models selected only the options the text stated. Smaller drops on L3b lie mostly within the variation between repeated runs.

 The questions were written from the same documents that the knowledge base holds, so this is an open-book test that favors forms which keep the original text.  In practical use, the documents would also be the user's own, so the setting is realistic, but how well each form generalizes to questions outside the corpus remains open. Two parts of the study do not rely on a question's own source: the gap test (\autoref{sec:gapfill}) and the case studies (\autoref{sec:case}), whose tasks are not benchmark questions.

Even with RAG, one in five L4 answers still contains a major error, and for some open-weight models far more (66.1\% for gpt-oss-120B). Because such an answer can lead to a bad process decision, reducing major errors matters more than a small gain in score, which motivates the improved retrieval in \autoref{sec:crrag}.

\subsection{Contextual and reranked retrieval (CR-RAG)}\label{sec:crrag}

 A likely cause of many remaining major errors is retrieval itself: a passage cut from its chapter loses what it is about, so a search can return text on the wrong process or material, and the best passage may rank too low to fit in the 2,000 words. CR-RAG changes two steps and nothing else (\appref{sec:kb}). Before the search, an LLM writes a short label for each passage that names its document and section. The search runs on the labeled passages, and each passage reaches the model with its label, so that the model and the engineer can see where a fact comes from; the labels count toward the 2,000 words \cite{anthropic2024contextual}. After the search, a reranking model reads the 50 best passages again and puts the most relevant first \cite{nogueira2019passage}. The corpus, the context budget and the prompt stay the same.

CR-RAG raises the overall score of all ten models over plain RAG (mean +1.4 points; \autoref{tab:aug}) and lowers the major-error rate of all ten, from 20.9\% to 17.3\% on average, half the closed-book rate (34.7\%); each effect is significant for eight of the ten models (\autoref{tab:newrag}). Weaker models gain most, about 2 points. The strongest models gain least because they are already close to the maximum: GPT-6.1 Sol and Claude Sonnet 5.5 gain less than one point in overall score, and GPT-6.1 Sol and Gemini 3.8 Flash already have few major errors (2.4\% and 5.7\% with RAG), so their changes are not significant. A test on three models showed that this gain comes from reranking: the labels alone did not change the score significantly, so their main value is to show where a fact comes from. The lower major-error rate, however, depends on the needed source being in the knowledge base. On the 937 gap questions, whose own source was removed (\autoref{sec:gapfill}), CR-RAG still scored 1.4 points above plain RAG but did not lower the major-error rate (41.9\% with CR-RAG against 41.1\% with plain RAG; \autoref{tab:newrag}).

 Compared with closed-book, CR-RAG adds 11.1 points to the open-weight models and 4.9 points to the proprietary ones (\autoref{tab:aug}), so the gap between them falls from 11.2 points closed-book to 5.0 points with CR-RAG. Qwen3.8-27B with CR-RAG scores 91.0\%, as high as Claude Haiku 5.5 with CR-RAG and above Gemini 3.8 Flash closed-book, with fewer major errors than Claude Haiku 5.5 (14.2\% against 22.6\%). The way knowledge is added therefore matters as much as the choice of model: with the right form of added knowledge, an open-weight model that runs locally over in-house documents comes close to a proprietary model, and no confidential data leave the organization, provided the labeling step also runs locally; the reranking that gives most of the gain already does.

\subsection{Agentic gap-filling workflow}\label{sec:gapfill}

The benchmark can also guide how missing knowledge is filled. Because every \bench{} question is tagged by topic and process and traced to its source, the failures show the areas where knowledge is missing. We tested this on the nine weakest areas, six processes and three topics (\appref{sec:gap_methods}), with two questions: can the system tell when it does not know enough, and can it find the missing knowledge by itself?

In the workflow (\autoref{fig:gaploop}; steps in \appref{sec:gap_methods}), a local open-weight model first checks whether the text retrieved for a question is sufficient to answer it. If it is, the tested model answers. If it is not, the answer is held back, a search agent looks for open documents that state the missing knowledge, and coverage is measured again with the extended knowledge base. We tested the workflow on the 937 benchmark questions of the nine areas, each with its own source removed from the knowledge base, so that the needed knowledge must come from other documents, as for a new question in practice.

The safety check makes the answers that reach the engineer more reliable. Without it, 24\% of the answers with a definite key would be wrong and 41\% of the open answers would contain a major error; with it, these shares fall to 11\% and 33\% (\autoref{tab:safety}). The check is strict, however: like an inspection gauge that also rejects some good parts, it also holds back about half of the answers that would have been correct. A held-back answer costs time, because the question goes to the search or to an expert, but it does not lead to a wrong decision.

The search added 873 open documents (\autoref{tab:search}). Before the search, the knowledge for 642 of the 937 gap questions was missing or only partly present, and for 24.2\% of all gap questions it was missing entirely; after the search, this share fell to 15.9\% (\autoref{tab:gapsum}). The new documents improved coverage for 191 of the 642 questions. For these 191 questions, scores rose by 8.5 points, against 0.4 points for the other 746 ($p<0.001$, seven models). We measured this gain on the same questions that guided the search, so for other questions the gain may be smaller. Gains were largest for processes governed by explicit design rules, such as roll forming and spinning, which handbooks and manufacturer guides publish openly, and smaller where the knowledge is tacit, such as hand forming and defect diagnosis. The samples per area are small, but they suggest that rule-based knowledge can be filled from open documents, whereas experience-based knowledge needs in-house records or experts; for those questions, the safety check warns the engineer instead.

\input{tables_v6/gap_summary}

The gain carries over to process planning: with the extended knowledge base, the mean case score rises from 80.5\% to 82.5\%, and the roll-forming plans, in one of the gap areas, improve most (\autoref{tab:gapsum}  and \autoref{fig:case10}b; all models in \autoref{tab:case10}). Part of this gain may come from the answer keys, some of which cite documents that the workflow added.

The workflow thus turns the benchmark from a score into a tool for improvement, in two ways. First, it makes the answers more reliable: when the retrieved text does not hold the needed knowledge, the model does not guess, and the question is held back instead of receiving a confident but wrong answer. Second, it shows where to improve: the tags that show where a model fails tell the search what to look for, and the held-back questions decide which documents are needed. Repeated over time, this loop would grow the knowledge base where the models are weakest, so that fewer questions need to be held back.

%% file: tables_v6/gap_summary.tex
\begin{table}[H]\centering\footnotesize
\caption{Gap filling in numbers. Before: CR-RAG with the original knowledge base. After: CR-RAG with the knowledge base extended by the 873 new documents. Gap questions: the 937 benchmark questions of the nine weak areas, each with its own source removed (seven models). Case studies: means over the ten models (\autoref{tab:case10}). }
\label{tab:gapsum}
\begin{tabular}{lrr}\toprule
 & Before & After \\\midrule
\multicolumn{3}{l}{\textit{Gap questions}}\\
Questions whose knowledge is not covered (\%) & 24.2 & 15.9 \\
Score gain where knowledge was added, 191 questions (points) & & +8.5 \\
Score gain on the other 746 questions (points) & & +0.4 \\\midrule
\multicolumn{3}{l}{\textit{Case studies}}\\
Mean case score (\%) & 80.5 & 82.5 \\
Plans with a critical error (\%) & 17 & 15 \\
Plans with a major error (\%) & 36 & 33 \\
\bottomrule\end{tabular}\end{table}

%% file: sections_v6/conclusion.tex
\section{Conclusion}\label{sec:conclusion}

This study asked what current LLMs know about sheet metal forming (SMF), where they fail, how well they plan real forming processes, and how their gaps can be closed. Four lessons follow.

First, current LLMs hold much of SMF knowledge as facts, but less as judgment. Every model recognizes the right option in at least 89\% of multiple-choice questions, whereas explaining a mechanism or judging a process choice is the hardest level for every model, and many of these answers contain a major error.

Second, the knowledge that closes these gaps is best added as documents when the model answers. Of the forms built from the same corpus, retrieval of source passages helped most, and CR-RAG halved the share of open answers with a major error. Open-weight models gained most, which makes a capable assistant for knowledge questions possible on local hardware, with the documents kept in-house; on complete process plans, they still trail the proprietary models.

Third, benchmark scores predict performance on engineering tasks. On ten process-planning cases, the models ranked almost as on the benchmark ($\rho = 0.93$), so the benchmark can be used to choose and improve a model before it is trusted with process planning.

Fourth, the benchmark also shows where knowledge is missing. In a first test, a search in the nine weakest areas cut the share of questions whose knowledge was not covered from 24\% to 16\%, and a safety check withheld answers that the retrieved text could not support. Rule-based process knowledge, such as that of roll forming and spinning, could be filled from open documents; where the knowledge rests on experience, such as defect diagnosis, the check warns the engineer instead of answering.

Several directions follow from this work. \bench{} tests knowledge written as text, whereas much of forming practice is read from drawings, forming limit diagrams and simulation results; adding such visual material is a natural next step. Questions written from in-house or newly published documents, which the models cannot have seen during training, and more case studies from industrial practice would widen the test, and grading major errors against a fixed list of error types would complement the LLM judge. Even with the best retrieval, some answers still contain a major error; connecting the model to forming calculators and simulation tools would let it check its numbers before it answers. Finally, the gap-filling workflow was built on public documents, and running it on in-house reports and try-out records is the step that will bring it into daily practice.

Sheet metal forming is only one of many manufacturing processes whose decisions rest on knowledge that is scattered, conditional and partly unwritten. Nothing in the approach is specific to it: because every question is tied to its source, the same benchmark can be built from the documents of another process, public or in-house, to measure what a model knows, supply what it lacks and warn the engineer where gaps remain. An engineer is trusted with a process only after demonstrating the knowledge it requires; \bench{} makes it possible to ask the same of an LLM.

%% file: sections_v6/methods.tex
\section{Methods}\label{sec:methods}\label{app:methods}

\subsection{Building the benchmark}\label{sec:construction}

 The corpus started from the authors' library of SMF documents and was extended with sources proposed by AI search agents, which followed a written brief: every source had to be found and opened online, DOIs were verified against Crossref, and sources were ranked by reliability, from peer-reviewed papers, standards and handbooks to trade and teaching material. The authors downloaded and checked the proposed sources. Of the 692 documents collected, 110 were removed as off-topic, not about forming, or duplicates, leaving 582, mostly journal and conference papers, books, technical reports, theses, manuals and technical web articles. An agent tagged each document with its topic category, processes and materials from its content, using written definitions for every tag. The 12 topic categories and 11 process groups were defined by the authors for this benchmark, so that each common topic and process of SMF has its own tag; their definitions are part of the released writing rules.

 Questions were written by AI agents based on Claude Opus 5.5. Each agent received the full text of a source (page images for scanned documents) and a fixed writing specification, and wrote one block of questions per source: one L1, one L2, one L3a and two L4 questions (one mechanism, one evaluation); long sources received several blocks from different chapters, and L3b questions were written in a separate round. A writer could leave out a level that its source did not support, most often L3a. The full writing rules are listed below. Every key fact had to come from the source, with page-cited quotes as evidence, and each question carries one topic category, its processes, materials and a difficulty rating.

 A separate agent, also based on Claude Opus 5.5 but without access to the writer's reasoning, checked every question against its source: whether the key is correct and the only defensible answer (recomputing every number), whether each quote exists and supports its fact, whether a missing condition allows another answer, and whether the tags fit. A script checked the format and that every quote appears in the source text. Four further checks, on duplicates, ambiguous L2 options, L3a tolerances and L3b keys, are described under quality control below; the benchmark was then frozen (v1.0), and all ten models were tested on the frozen version, identified by content hashes. Because all models had to answer the same version, no question was changed after the benchmark was frozen. On this frozen version, we checked 500 questions against their sources in two independent checks: 400 questions, five from each of 80 randomly chosen sources, and 100 further questions, 20 per level. Of these, 97\% and 99\% were correct, and most of the rest were unclearly worded rather than wrongly keyed. Given the source text and a detailed writing specification, AI agents can therefore write domain questions that experts judge correct. The source documents are public, so some may have been part of the models' training data \cite{sainz2023contamination,golchin2024timetravel}; the paraphrasing rule below limits answers from memorized text.

\begin{figure}[H]
\centering
\includegraphics[width=0.9\linewidth]{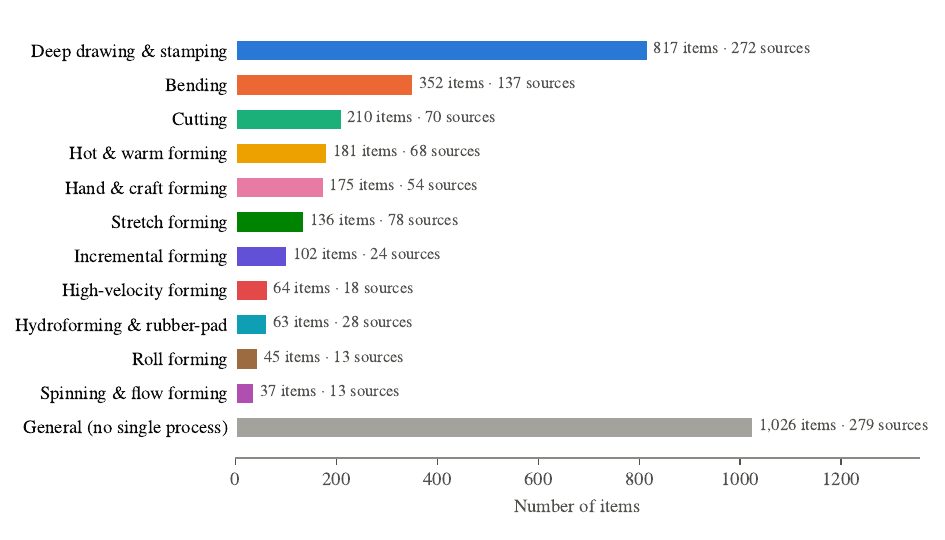}
\caption{Items and source documents per forming process in \bench. An item can involve more than one process; ``general'' items treat knowledge common to all processes.}
\label{fig:processes}
\end{figure}

\textit{Coverage of forming processes.} \autoref{fig:processes} shows how many items and source documents of \bench concern each forming process.

\textit{Item record.} Every item records: a unique identifier and the identifier of its source document; its level and question type; the question text (stem); the answer key in the form its level requires (the correct option for L1, the set of correct options for L2, a value with unit and absolute tolerance for L3a and L3b, and a reference answer with four key points for L4); one of twelve topic categories and a finer subtopic; the forming processes and sheet materials it concerns; a difficulty rating (easy, medium or hard); and an evidence field with verbatim quotes and page numbers that support every part of the key. L3b items also store their worked solution steps.

\textit{Writing rules.} The main rules of the writing specification were:
\begin{itemize}
\item \emph{Source-grounded.} Every key fact comes from the block's own source. General knowledge may be used for wording, never as evidence.
\item \emph{Domain knowledge, not source trivia.} Stems never refer to ``this study'', figures, authors or brand names, and a specialist who has not read the source must be able to answer.
\item \emph{Self-contained and leak-free.} The stem states every condition the answer depends on and contains no words that reveal the key.
\item \emph{Paraphrased.} No run of eight or more words is copied from the source into a stem, option or answer, so that models cannot answer from memorized text.
\item \emph{Balanced options.} Options are of similar length; the correct letters and the number of correct L2 options are balanced; and a flip test ensures that no false option becomes true when one word is changed.
\item \emph{Level-specific rules.} L3 tolerances initially followed a fixed table by quantity (e.g.\ $\pm5\%$ for forces) and were later tightened (see below). Each L4 key point must be one that a specialist could reach from general SMF knowledge without reading the source, must still be traceable to the source, and must contain only one claim.
\end{itemize}

\textit{Quality control.} After writing and verification, the following checks were made:
\begin{itemize}
\item \emph{Deduplication.} Candidate pairs were found by word-overlap similarity (term frequency--inverse document frequency, TF-IDF), which scores two questions as similar when they share many words that are rare in the rest of the benchmark, and each pair was then judged by an agent; 174 duplicate items were removed in three rounds.
\item \emph{L2 ambiguity.} Before the dataset was frozen, the options that four models (Gemini 3.8 Flash, Gemini 3.5 Flash-Lite, Claude Sonnet 5.5 and Claude Haiku 5.5) answered wrongly were checked against their sources, and ambiguous options were reworded; a control audit re-read 60 questions that all four answered correctly.
\item \emph{L3a tolerances.} Tolerances were tightened by a fixed rule, without looking at model answers, for 253 items (median $\pm5\%$ to $\pm1\%$). A recomputation without access to the keys placed 278 of 279 derived answers inside the new bands and found no wrong key; 24 under-specified items were clarified.
\item \emph{L3b.} Of 170 planned multi-step items, 139 were kept. An independent recomputation without access to the keys agreed with 137 of the 139 keys; after review, one key was corrected and the wording of two questions was clarified.
\end{itemize}

\subsection{Models and settings}\label{sec:models}

We tested ten LLMs: six proprietary models from three developers, a larger and a smaller model each from OpenAI (GPT-6.1 Sol, GPT-6 Luna), Anthropic (Claude Sonnet 5.5, Claude Haiku 5.5) and Google (Gemini 3.8 Flash, Gemini 3.5 Flash-Lite), and four open-weight models that can be run on local hardware: Gemma-4-31B-IT, gpt-oss-120B, and two generations of Qwen (Qwen3.6-27B and Qwen3.8-27B) to see whether a newer version of the same model knows more. Proprietary models were called through their providers' APIs with default settings, including the default thinking or reasoning effort. Open-weight models ran locally with vLLM \cite{kwon2023vllm} on two NVIDIA RTX PRO 6000 Blackwell GPUs, with their default sampling settings and thinking turned on; gpt-oss-120B used its released MXFP4 weights. The output limit was 32,768 tokens (16,384 for gpt-oss-120B). Every model received the same system prompt and answer format, answered zero-shot and once per question and condition. Repeated runs of two models changed the overall score by at most 0.4 points. An answer without a readable final answer counts as wrong; this happened rarely (at most 0.5\% per model), except for Qwen3.8-27B, whose thinking sometimes ran past the output limit (5.2\% closed-book). Model identifiers and generation settings are listed in \autoref{tab:settings}, and the results of every model on every level in \appref{app:full}.

\input{tables_v6/settings_v2}

\subsection{Forms of added knowledge}\label{sec:kb}

All knowledge forms were built from the same 582 documents and give the model at most 2,000 words of context, placed before the unchanged question. Retrieval was done once, offline, so every model received the same context for a question. The search query is the question as the model sees it, including the options for L1 and L2; the same query was used for every form. Fine-tuning, a third way of adding knowledge \cite{ovadia2024finetuning_vs_rag}, needs new training for every update and can add errors \cite{gekhman2024newknowledge}; it is outside the scope of this study. The forms of added knowledge compared here are as follows:

\textit{RAG.} The text of each document was split into 18,815 passages of about 400 words with an overlap of 60 words. Passages were found by a hybrid search that combines word matching (BM25) \cite{robertson2009bm25} and dense embeddings (Qwen3-Embedding-0.6B) \cite{zhang2025qwen3embedding} by reciprocal-rank fusion \cite{cormack2009rrf}, and the best passages were added until the 2,000 words were filled.

\textit{OKF.} Claude Haiku 5.5 read every document, scanned ones as page images, and wrote concept notes with page-cited facts. Notes on the same concept were merged, and the result was written as 5,985 concept pages and 576 reference pages with 30,182 links, following the Open Knowledge Format \cite{google2026okf}. We checked a random sample of 400 statements against their cited source pages with the judge and found 95\% supported. Retrieval used the same search over concept pages: the best pages were added first, then pages linked to them, until the 2,000 words were filled; because the best pages are often long, linked pages were seldom reached.

\textit{Hybrid.} The hybrid combines 1,300 words of RAG passages with 700 words of the best-matching sections of OKF pages.

\textit{CR-RAG.} CR-RAG uses the RAG passages with two changes. Before indexing, Claude Haiku 5.5 wrote a short label for each passage that places it in its document and section \cite{anthropic2024contextual}, and the search runs on the labeled passages. Each passage is given to the model with its label, and the labels count toward the 2,000 words. After the search, a reranking model (Qwen3-Reranker-4B) \cite{zhang2025qwen3embedding} scores the 50 best passages against the question \cite{nogueira2019passage}, and the context is filled in the new order. To measure retrieval quality, we counted how often the context contains the evidence quote of the question: 62.9\% of questions for RAG, 70.9\% for CR-RAG and 11.7\% for OKF.

\subsection{Scoring and judge}\label{sec:scoring}

Each level has one fixed metric, and the score of a level is the mean item score over its items, in per cent. For L1, L2 and L3, the answer is read automatically from the final answer line; if that line is missing, a last line that contains only letters or only a number is accepted, and an answer that still cannot be read counts as wrong. An L1 answer is correct if it gives the keyed option. An L2 answer is correct only if it selects exactly the set of correct options; we also report precision and recall over all options, which show whether errors come from adding wrong options or from leaving out correct ones. An L3a or L3b answer is correct if it lies within the item's tolerance, an absolute value in the item's unit set to about 1\% of the key (median 1.0\% for both levels); it is wider, up to 5\%, only for L3a items whose source values are rounded or read from charts. Each L4 item has four key points. The judge marks each one as covered (1), partly covered (0.5) or missing (0), judging ideas rather than wording, and the item score is the mean of the four. The judge also lists wrong claims and marks a claim as \emph{major} if it would mislead an engineer. We report the share of answers with a major error separately, because a fluent answer can cover the key points and still give dangerous advice.

 L1o and L4 answers are graded by Gemini 4 Argon, which is not one of the tested models \cite{zheng2023judge}. For L1o, the judge sees the question, the reference answer and common wrong answers, and marks an answer correct only if it states the key idea without contradicting it or hedging between alternatives. For L4, it sees the question, the reference answer and the four key points. It returns fixed-format JSON with a short reason for each grade. To check the judge, we graded 100 L4 answers, ten per model, without knowing which model wrote them or how the judge graded them. On key points, the two agreed closely (quadratic-weighted Cohen's $\kappa = 0.82$ \cite{cohen1968weighted}), and both ranked the ten models in nearly the same order (Spearman $\rho = 0.95$). On 60 further L4 answers, graded independently, the human key-point grades agreed with the judge almost as closely (weighted $\kappa = 0.79$). On major errors, agreement was moderate \cite{landis1977measurement} (79\%, unweighted Cohen's $\kappa = 0.50$ \cite{cohen1960coefficient}); the judge flagged more answers than we did. On a second set of 50 L4 answers, half of them flagged by the judge, we agreed with the judge on major errors in 84\% of cases ($\kappa = 0.68$). The questions were written by Claude Opus 5.5 and graded by a Gemini model, so no model both wrote and graded the benchmark \cite{panickssery2024selfpref}, and neither family is favored in the results: GPT-6.1 Sol has the highest overall score, and the human grades ranked the models in nearly the same order as the judge.

 The overall score is the mean of the six level scores (L1, L1o, L2, L3a, L3b and L4), so each level counts the same, whatever its number of questions. To test whether two conditions differ, we compared them on the same questions with a paired sign-flip permutation test (20,000 permutations). Each question is weighted as in the overall score. To test an effect across all models, we pooled the models into one test. Major-error rates of two conditions are compared with an exact McNemar test \cite{mcnemar1947}. Because questions from the same source are not independent, 95\% confidence intervals come from a bootstrap over sources with 2,000 resamples. The $p$-values are not corrected for multiple comparisons, so we emphasize effects that point the same way for most models.

\subsection{Case studies}\label{sec:case_methods}

\textit{Tasks and answer keys.} Each task was written to fixed rules set by the authors. (1) The task must be realistic: it gives one part, its material and dimensions and the available equipment, and asks for a process plan with calculations, the main defect risks and remedies, and a final block of numbers, so that every decision can be checked automatically. (2) Every key value must be supported by a page-cited source from the corpus or the new references. (3) Each key has six to nine numerical checks, each with an accepted range wide enough for every common textbook method and narrow enough to reject wrong ones. (4) The one to three conditions whose failure would scrap a part or break a tool, such as too few draws, are marked as critical. (5) Each key also lists four key points that an expert answer must contain, and a worked solution. (6) A key may be corrected only when a source shows it is wrong, never to agree with a model's answer, and every answer is then scored with the corrected key. Following these rules, an AI agent (Claude Opus 5.5) drafted each task and key. To check it, a second agent solved every task without seeing the key, as a second engineer would; where the two solutions differed and both were supported by sources, the range was widened to accept both methods. We then checked all ten keys value by value against the cited sources and corrected them where needed, and every answer was scored with the final keys. A researcher who was not involved in writing the keys also checked all ten keys against the cited sources and found no errors.

\textit{Inputs and outputs.} For each task, a model received two inputs in the closed-book condition and three in the two CR-RAG conditions, before and after gap filling. (1) The benchmark's system prompt, which asks it to answer from its own knowledge or, under the CR-RAG conditions, to use the reference text where it is relevant and correct. (2) The task text, which gives the part (material, thickness and dimensions) and the available equipment, and lists the decisions to be made; for the roll-formed part, these are the strip width, the number of forming passes, the bend angle at each pass, the overbend, the edge strain and the minimum shaft diameter, followed by the defect risks and how to prevent them. (3) Under the CR-RAG conditions only, 2,000 words of retrieved text, placed before the task and retrieved once with the task text as the query, so that every model saw the same text. The model returned a written plan that explains its reasoning and calculations and discusses the defect risks and remedies. At the end of the plan, the model listed its final numbers in a fixed machine-readable format (JSON), one number per decision, for example the strip width and the number of forming passes for the roll-formed part, so that a script can check each number automatically (\appref{app:cases}). The written plan is graded for key points and wrong claims, and the final numbers against the numerical checks.

\textit{Runs.} Each model answered each task three times under each condition: closed-book, with CR-RAG, and with CR-RAG over the knowledge base extended by the gap-filling workflow (30 answers per model and condition), with the settings of the benchmark. Answers that reached the output limit before the JSON block were asked again with a larger limit, up to three times (44,000 tokens for Qwen3.8-27B, whose thinking often runs long); answers still cut off count as critical errors.

\textit{Scoring.} A script reads the final block and marks each check as passed or failed. Gemini 4 Argon grades the four key points as on L4 (1, 0.5 or 0) and flags technically wrong claims, marking as major those that would lead to a poor or unsafe plan. The judge also receives the methods that the key accepts, so that a plan is not marked wrong for a valid method that gives a different value. On 20 plans, two per case, we agreed with the judge on major errors in 90\% of cases ($\kappa = 0.76$); the judge was the stricter grader. The case score is the mean of the share of passed checks and the key-point coverage, each weighted one half. A plan has a critical error if a critical check fails or no final block can be read. Benchmark and case results are compared by the Spearman rank correlation between each model's overall benchmark score and its mean case score, with a permutation $p$-value. All tasks, keys and scoring rules are given in \appref{app:cases} and released with the benchmark.

\subsection{Agentic gap-filling workflow}\label{sec:gap_methods}

\begin{figure}[H]
\centering
\includegraphics[width=\linewidth]{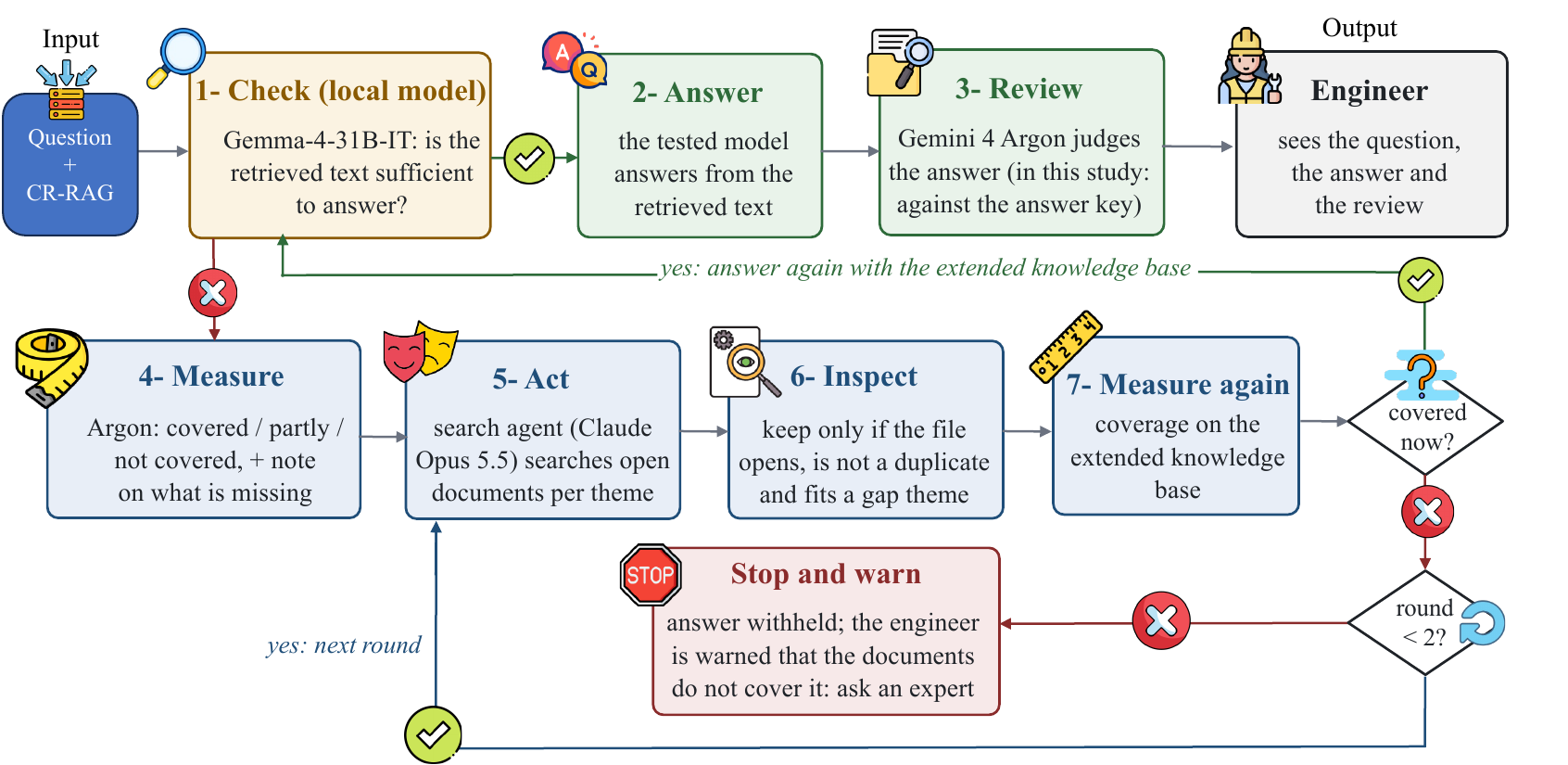}
\caption{Agentic gap-filling loop. A local model checks whether the retrieved text is sufficient (1). If it is, the tested model answers (2), Gemini 4 Argon reviews the answer (3), and the engineer sees both. If it is not, the question enters the closed-loop search for missing knowledge (4--7). Questions that become covered are answered with the extended knowledge base; after two rounds, the remaining ones are withheld and the engineer is warned.}
\label{fig:gaploop}
\end{figure}

\textit{Workflow.} The workflow follows seven steps (\autoref{fig:gaploop}), like closed-loop process control: it measures, acts and measures again. Its input is an engineer's question together with the text that CR-RAG retrieves for it from the knowledge base. Its output is either an answer with its review, or a warning that the documents do not cover the question and an expert should answer; along the way, the knowledge base grows with the new documents.
\begin{enumerate}\itemsep0pt
\item \emph{Check.} Before any answer is shown, a local open-weight model (Gemma-4-31B-IT) reads the question and the text retrieved by CR-RAG and decides whether the text is sufficient to answer it \cite{joren2025sufficient}.
\item \emph{Answer.} If it is sufficient, the tested model answers from the retrieved text.
\item \emph{Review.} Gemini 4 Argon reviews the answer, and the engineer sees the question, the answer and the review together.
\item \emph{Measure.} If the text is not sufficient, the answer is held back and the question joins the gap list of its area. Gemini 4 Argon then records, for each gap question, whether its knowledge is covered, partly covered or not covered, with a short note on what is missing.
\item \emph{Act.} For each area, an AI search agent (Claude Opus 5.5) groups these notes into themes and searches for openly available documents that state the missing knowledge, such as handbooks, reviews, theses and manufacturer guides.
\item \emph{Inspect.} Each new document is kept only if it opens, is not a duplicate of an existing one and fits a gap theme.
\item \emph{Measure again.} The accepted documents are labeled and indexed for CR-RAG like the original corpus, and coverage is measured again. Questions that are now covered are answered with the extended knowledge base.
\end{enumerate}
After two rounds, questions that are still not covered stay held back, and the engineer is told that the documents do not cover them and an expert should answer.

\textit{Gap questions.} The nine weak areas were defined by the benchmark tags: three topic categories (quality and defects, formability and failure, safety) and six processes (roll forming, hand and craft forming, spinning and flow forming, high-velocity forming, hydroforming and rubber-pad forming, stretch forming). The gap set contains every benchmark question tagged with at least one of these nine areas, 937 questions in total; a question with two or more of these tags is counted once. For every gap question, the question's own source was removed from the knowledge base, so that the test asks whether \emph{other} documents hold the needed knowledge, as for a new question in practice. All conditions used CR-RAG with the same 2,000-word context.

\textit{Safety check.} Gemma-4-31B-IT ran locally with vLLM, with thinking on. It received the question (with options for L1 and L2) and the retrieved text, but not the answer key or a model answer, and returned in JSON whether the text is sufficient and a reason of at most 20 words. General background on the topic did not count as sufficient.

\textit{Coverage check.} Gemini 4 Argon received the question, its key and the eight best passages of the knowledge base, found by the same hybrid search with the question's own source removed. It judged from the passages only whether the needed knowledge is covered, partly covered or not covered, and wrote a short note on what is missing. The coverage check was run twice, once on the original and once on the extended knowledge base, to measure how many gaps the new documents closed. Because it needs the answer key, it is used here only to evaluate the workflow. In real use, where there is no answer key, the gap list is formed by the questions that the safety check holds back.

\textit{Search and inspection.} Each of the nine areas had one search agent (Claude Opus 5.5). In the second batch, the agent received the coverage notes of its area, which say what knowledge is missing, and a written brief with four tasks: group the missing knowledge into themes, search for openly available documents that state it, prefer handbooks, reviews, theses, standards summaries and manufacturer guides, and download each document. In the first batch, the agent first received a list of subtopics of its area; after a first coverage check, a second search round was given the coverage notes. The search had two stop points: each agent was given a target number of documents in its brief (\autoref{tab:search}), and the workflow allows at most two search rounds, after which questions that are still not covered go to an expert. The first-batch areas were searched in two rounds and the second-batch areas in one (\autoref{tab:search}). Every downloaded document was then inspected in three steps. First, a script rejected files that did not open or contained no readable text. Second, it rejected near-duplicates: documents that shared more than 30\% of their eight-word sequences with the existing corpus or with another new document. Third, off-topic documents were removed after a check of their content. Scanned documents were converted to text by optical character recognition. The 873 accepted documents were split into passages, labeled and indexed exactly like the original corpus (\appref{sec:kb}).

\textit{Search batches.} \autoref{tab:search} lists the documents found for each of the nine gap areas. The areas were searched in two batches. In the first batch (roll forming, quality and defects, hand and craft forming), each agent received a list of subtopics of its area and was asked for at least 50 documents. In the second batch (the other six areas), each agent received the gap questions of its area whose knowledge was partly or not covered, with notes on what was missing, and a target number of documents set roughly by the number of these questions. After inspection, 873 documents were kept.

\begin{table}[H]\centering\footnotesize
\caption{Search for new documents by gap area. Questions: gap questions of the area whose knowledge was partly or not covered, given to the agent (second batch only). Target: documents asked for in the agent's brief. Kept: documents that passed the inspection and were added to the knowledge base.}
\label{tab:search}
\begin{tabular}{llrrr}\toprule
Area & Batch & Questions & Target & Kept \\\midrule
Roll forming & 1 & -- & $\ge$50 & 195 \\
Quality and defects & 1 & -- & $\ge$50 & 169 \\
Hand and craft forming & 1 & -- & $\ge$50 & 114 \\
Formability and failure & 2 & 218 & 80--120 & 109 \\
High-velocity forming & 2 & 54 & 40--60 & 73 \\
Hydroforming and rubber-pad forming & 2 & 45 & 40--60 & 64 \\
Stretch forming & 2 & 89 & 50--70 & 57 \\
Safety & 2 & 61 & 40--60 & 52 \\
Spinning and flow forming & 2 & 25 & 30--50 & 40 \\\midrule
\textit{Total} & & & & 873 \\
\bottomrule\end{tabular}\end{table}

\textit{Test.} Seven models (Claude Haiku 5.5, Gemini 3.5 Flash-Lite, GPT-6 Luna, Gemma-4-31B-IT, Qwen3.6-27B, Qwen3.8-27B and gpt-oss-120B) answered the gap questions with the original and with the extended knowledge base, and the answers were scored as in \appref{sec:scoring}. Six of these models, all but Qwen3.8-27B, also answered the gap questions with plain RAG, to compare it with CR-RAG when the source of a question is absent (\autoref{sec:crrag}). A question counts as \emph{knowledge added} if its coverage verdict improved with the extended knowledge base (191 questions, 30\% of the 642 whose knowledge was missing or only partly present) and as \emph{no change} otherwise. For each question, we computed the score gain from the original to the extended knowledge base and compared the mean gain of the two groups. Because the models answered twice, scores change somewhat even without new knowledge; this noise affects both groups alike, so it cancels in the comparison. The $p$-value comes from a one-sided permutation test: the group labels were shuffled randomly over the questions 10,000 times, and $p$ is the share of shuffles that gave a difference at least as large as the one observed.

\textit{Detailed results.} \autoref{tab:safety} gives the full results of the safety check. It held back 84\% of the wrong answers and 64\% of the answers with a major error, and also about half of the good open answers and somewhat more of the other correct answers. After gap filling, fewer answers are held back (45\% instead of 55\% of the open answers), and more good answers reach the engineer, while the answers shown stay as reliable. By area, the largest gains from the new documents were in spinning and roll forming (about 5 points each); the samples per area are small. Open documents have limits: some are web pages of uneven quality, and few contain the in-house or shop-floor knowledge that the remaining gaps need. In the case studies, all ten models score higher with the extended knowledge base than closed-book, and nine of ten higher than with CR-RAG alone ($p < 0.01$); the share of plans with a critical error falls from 17\% to 15\%, and the share with a major error from 36\% to 33\%. The mean roll-forming score rises from 66\% closed-book and 69\% with CR-RAG alone to 79\% (\autoref{fig:case10}b), as the new documents give the rules for edge strain and forming passes; the share of plans that pass the edge-strain check rises from 37\% to 70\%. Each part has one fixed answer key, used for all conditions. For some parts, mainly hydroforming, flow forming and roll forming, this key also cites documents that the gap-filling workflow added; part of their gain after gap filling may therefore come from retrieving these same documents.

\input{tables_v6/safety}

%% file: tables_v6/settings_v2.tex
\begin{table}[H]\centering\footnotesize
\caption{Model identifiers and generation settings. All models use the default sampling settings of their API or of the model's generation configuration; proprietary models were run through their providers' APIs, open-weight models locally with vLLM~0.31, in bfloat16 except gpt-oss-120B, which uses its released MXFP4 weights. The prompts, answer parsing, scoring and judge instructions are released with the benchmark.}
\label{tab:settings}
\begin{tabular}{ll}\toprule
Model & Identifier \\\midrule
GPT-6.1 Sol & \texttt{gpt-6.1-sol} (batch API) \\
GPT-6 Luna & \texttt{gpt-6-luna} (batch API) \\
Claude Sonnet 5.5 & \texttt{claude-sonnet-5-5} (API) \\
Claude Haiku 5.5 & \texttt{claude-haiku-5-5} (API) \\
Gemini 3.8 Flash & \texttt{gemini-3.8-flash} (API) \\
Gemini 3.5 Flash-Lite & \texttt{gemini-3.5-flash-lite} (API) \\\midrule
Gemma-4-31B-IT & \texttt{google/gemma-4-31b-it} \\
Qwen3.6-27B & \texttt{Qwen/Qwen3.6-27B} (rev.\ \texttt{6a9e13b}) \\
Qwen3.8-27B & \texttt{Qwen/Qwen3.8-27B} (rev.\ \texttt{1d4bf0f}) \\
gpt-oss-120B & \texttt{openai/gpt-oss-120b} (rev.\ \texttt{b5c939d}) \\\midrule
\multicolumn{2}{l}{\textit{Models with other roles}}\\
Judge: Gemini 4 Argon & \texttt{gemini-4-argon} (API), JSON output \\
Item writer and checker; search agent & Claude Opus 5.5 (\texttt{claude-opus-5-5}) \\
OKF pages; contextual labels & Claude Haiku 5.5 (\texttt{claude-haiku-5-5}) \\
Retrieval embedding & \texttt{Qwen/Qwen3-Embedding-0.6B} \\
Reranker (CR-RAG) & \texttt{Qwen/Qwen3-Reranker-4B} \\
Safety check & Gemma-4-31B-IT, local, thinking on \\
\bottomrule\end{tabular}\end{table}

%% file: tables_v6/safety.tex
\begin{table}[H]\centering\footnotesize
\caption{Safety check before and after gap filling, on the gap questions whose own source was removed from the knowledge base (seven models; local Gemma-4-31B-IT check). Errors are major errors for open answers (L4) and wrong answers for answers with a definite key (L1o--L3). Held back: the check found the retrieved text insufficient, so the answer goes to an expert instead.}
\label{tab:safety}
\begin{tabular}{l*{4}{>{\raggedleft\arraybackslash}p{1.2cm}}}\toprule
 & \multicolumn{2}{c}{\begin{tabular}{@{}c@{}}Open answers\\(L4)\end{tabular}} & \multicolumn{2}{c}{\begin{tabular}{@{}c@{}}Answers with a definite\\key (L1o--L3)\end{tabular}}\\\cmidrule(lr){2-3}\cmidrule(lr){4-5}
 & Before & After & Before & After \\\midrule
Answers held back (\%) & 55 & \textbf{45} & 64 & \textbf{56} \\
Good answers that reach the engineer (per 100) & 30 & \textbf{38} & 32 & \textbf{40} \\
Errors without the check (\%) & 41 & 39 & 24 & 22 \\
Errors among the answers shown (\%) & 33 & \textbf{31} & 11 & \textbf{8.5} \\
\bottomrule\end{tabular}\end{table}

%% file: tables_v6/supp_full.tex
{\footnotesize
\begin{longtable}{llrrrrrrrr}
\caption{All models, all conditions, all levels (\%). Level and overall scores: higher is better. Major-error rate: share of L4 answers with a major error; lower is better. Overall: mean of the six level scores.}\label{tab:supp_full}\\\toprule
\multirow{2}{*}{Model} & \multirow{2}{*}{Condition} & \multicolumn{6}{c}{Level score (\%)} & \multicolumn{1}{r}{Major-error} & \multicolumn{1}{r}{Overall}\\\cmidrule(lr){3-8}
 & & L1 & L1o & L2 & L3a & L3b & L4 & \multicolumn{1}{r}{rate (\%)} & \multicolumn{1}{r}{score (\%)} \\\midrule\endhead
GPT-6.1 Sol & Closed-book & 100.0 & 93.4 & 95.9 & 99.1 & 100.0 & 68.0 & 4.8 & 92.7 \\
 & OKF & 99.8 & 96.6 & 96.4 & 99.7 & 98.6 & 74.4 & 3.2 & 94.3 \\
 & RAG & 100.0 & 98.5 & 97.4 & 99.1 & 99.3 & 77.7 & 2.4 & 95.3 \\
 & Hybrid & 100.0 & 97.8 & 97.7 & 99.1 & 97.8 & 78.3 & 2.3 & 95.1 \\
 & CR-RAG & 100.0 & 99.0 & 97.5 & 99.7 & 97.8 & 80.3 & 1.6 & 95.7 \\
\midrule
Claude Sonnet 5.5 & Closed-book & 99.5 & 92.6 & 86.9 & 98.0 & 99.3 & 72.1 & 21.5 & 91.4 \\
 & OKF & 99.7 & 94.8 & 91.2 & 98.8 & 97.8 & 77.6 & 24.4 & 93.3 \\
 & RAG & 99.7 & 97.0 & 90.6 & 98.8 & 97.8 & 81.5 & 17.2 & 94.2 \\
 & Hybrid & 100.0 & 96.1 & 91.2 & 98.5 & 96.4 & 82.1 & 20.2 & 94.1 \\
 & CR-RAG & 99.8 & 97.3 & 92.6 & 98.3 & 97.1 & 84.4 & 13.4 & 94.9 \\
\midrule
Gemini 3.8 Flash & Closed-book & 99.5 & 93.4 & 90.4 & 98.3 & 97.8 & 63.5 & 15.4 & 90.5 \\
 & OKF & 99.7 & 96.6 & 90.7 & 99.4 & 97.8 & 70.7 & 8.5 & 92.5 \\
 & RAG & 100.0 & 98.3 & 90.6 & 99.4 & 98.6 & 73.3 & 5.7 & 93.4 \\
 & Hybrid & 100.0 & 97.6 & 90.4 & 99.4 & 98.6 & 73.9 & 6.1 & 93.3 \\
 & CR-RAG & 100.0 & 99.0 & 92.7 & 99.7 & 99.3 & 75.7 & 4.8 & 94.4 \\
\midrule
GPT-6 Luna & Closed-book & 98.0 & 84.8 & 87.8 & 94.5 & 93.5 & 55.1 & 14.5 & 85.6 \\
 & OKF & 98.8 & 89.5 & 87.6 & 96.2 & 97.1 & 61.4 & 11.1 & 88.4 \\
 & RAG & 99.5 & 93.6 & 90.1 & 97.7 & 96.4 & 66.1 & 7.9 & 90.6 \\
 & Hybrid & 99.5 & 92.6 & 87.1 & 96.5 & 96.4 & 66.3 & 8.0 & 89.7 \\
 & CR-RAG & 100.0 & 95.9 & 90.6 & 97.1 & 96.4 & 69.9 & 5.7 & 91.7 \\
\midrule
Claude Haiku 5.5 & Closed-book & 96.0 & 81.8 & 74.7 & 94.5 & 87.1 & 62.3 & 40.6 & 82.7 \\
 & OKF & 98.3 & 90.9 & 75.9 & 96.8 & 94.2 & 69.0 & 40.7 & 87.5 \\
 & RAG & 98.8 & 93.1 & 80.0 & 96.8 & 92.1 & 74.5 & 26.3 & 89.2 \\
 & Hybrid & 99.3 & 93.6 & 78.7 & 98.0 & 95.7 & 73.9 & 32.0 & 89.9 \\
 & CR-RAG & 99.7 & 96.1 & 83.3 & 95.9 & 92.8 & 77.6 & 22.6 & 90.9 \\
\midrule
Gemini 3.5 Flash-Lite & Closed-book & 95.1 & 78.4 & 76.4 & 88.4 & 64.7 & 51.1 & 41.2 & 75.7 \\
 & OKF & 97.5 & 83.3 & 70.6 & 89.0 & 64.0 & 53.9 & 25.1 & 76.4 \\
 & RAG & 98.7 & 88.3 & 75.2 & 91.0 & 57.6 & 58.7 & 16.6 & 78.2 \\
 & Hybrid & 98.5 & 89.7 & 78.5 & 90.1 & 59.0 & 61.2 & 18.7 & 79.5 \\
 & CR-RAG & 99.2 & 93.1 & 79.7 & 90.4 & 54.7 & 63.4 & 13.6 & 80.1 \\
\midrule
Gemma-4-31B-IT & Closed-book & 96.1 & 76.7 & 76.9 & 91.6 & 85.6 & 48.2 & 33.4 & 79.2 \\
 & OKF & 98.3 & 82.9 & 68.9 & 95.9 & 84.2 & 51.9 & 23.5 & 80.4 \\
 & RAG & 99.3 & 89.7 & 75.9 & 95.3 & 84.2 & 57.9 & 16.3 & 83.7 \\
 & Hybrid & 99.7 & 88.7 & 74.7 & 96.2 & 80.6 & 57.4 & 17.9 & 82.9 \\
 & CR-RAG & 99.5 & 92.6 & 78.2 & 94.2 & 85.6 & 60.9 & 12.9 & 85.2 \\
\midrule
Qwen3.6-27B & Closed-book & 93.1 & 76.9 & 73.9 & 89.8 & 88.5 & 51.1 & 54.1 & 78.9 \\
 & OKF & 97.8 & 84.5 & 81.0 & 93.6 & 81.3 & 60.9 & 35.6 & 83.2 \\
 & RAG & 98.8 & 90.5 & 83.3 & 94.5 & 84.9 & 65.5 & 30.9 & 86.3 \\
 & Hybrid & 99.3 & 91.9 & 85.0 & 95.9 & 85.6 & 66.1 & 31.0 & 87.3 \\
 & CR-RAG & 99.8 & 93.4 & 86.4 & 95.3 & 85.6 & 68.8 & 26.3 & 88.2 \\
\midrule
Qwen3.8-27B & Closed-book & 95.1 & 73.5 & 70.1 & 86.0 & 81.3 & 52.7 & 40.8 & 76.5 \\
 & OKF & 98.2 & 87.3 & 85.8 & 96.5 & 85.6 & 64.8 & 24.7 & 86.4 \\
 & RAG & 99.0 & 92.6 & 89.1 & 97.4 & 87.8 & 69.1 & 19.5 & 89.2 \\
 & Hybrid & 99.5 & 94.1 & 91.9 & 98.0 & 87.1 & 69.9 & 18.7 & 90.1 \\
 & CR-RAG & 99.7 & 94.8 & 91.7 & 96.2 & 89.9 & 73.8 & 14.2 & 91.0 \\
\midrule
gpt-oss-120B & Closed-book & 89.2 & 63.3 & 62.8 & 79.1 & 61.2 & 42.0 & 80.9 & 66.3 \\
 & OKF & 96.1 & 82.6 & 74.5 & 91.0 & 59.7 & 55.5 & 69.7 & 76.6 \\
 & RAG & 97.1 & 86.8 & 81.3 & 87.5 & 61.2 & 59.4 & 66.1 & 78.9 \\
 & Hybrid & 98.7 & 86.7 & 80.3 & 90.1 & 62.6 & 60.3 & 63.1 & 79.8 \\
 & CR-RAG & 99.3 & 90.5 & 83.0 & 88.7 & 59.7 & 63.4 & 57.6 & 80.8 \\
\bottomrule\end{longtable}}

%% file: tables_v6/newrag.tex
\begin{table}[H]\centering\footnotesize\setlength{\tabcolsep}{5pt}
\caption{Plain RAG against contextual and reranked RAG (CR-RAG), full benchmark, same 2,000-word budget (\%). Overall score: mean of the six level scores, higher is better; $p$: paired sign-flip test on the overall score. L4 coverage: key-point coverage, higher is better; Major-error rate: share of L4 answers with a major error, lower is better; $p$ from an exact McNemar test. Last row: the 937 gap questions with their own source removed from the knowledge base (\autoref{sec:gapfill}), mean of six models (Claude Haiku 5.5, Gemini 3.5 Flash-Lite, GPT-6 Luna, Gemma-4-31B-IT, Qwen3.6-27B, gpt-oss-120B); here the overall score is the mean of L1o, L2, L3 and L4 coverage, and the tests are pooled over the six models.}
\label{tab:newrag}
\begin{tabular}{lrrrrrrrrr}\toprule
\multirow{2}{*}{Model} & \multicolumn{4}{c}{Overall score (\%)} & \multicolumn{2}{c}{L4 coverage (\%)} & \multicolumn{3}{c}{Major-error rate (\%)}\\\cmidrule(lr){2-5}\cmidrule(lr){6-7}\cmidrule(lr){8-10}
 & RAG & CR-RAG & $\Delta$ & $p$ & RAG & CR-RAG & RAG & CR-RAG & $p$ \\\midrule
GPT-6.1 Sol & 95.3 & 95.7 & +0.4 & 0.117 & 77.7 & 80.3 & 2.4 & 1.6 & 0.121 \\
Claude Sonnet 5.5 & 94.2 & 94.9 & +0.7 & 0.119 & 81.5 & 84.4 & 17.2 & 13.4 & 0.006 \\
Gemini 3.8 Flash & 93.4 & 94.4 & +1.0 & $<$0.001 & 73.3 & 75.7 & 5.7 & 4.8 & 0.348 \\
GPT-6 Luna & 90.6 & 91.7 & +1.1 & 0.014 & 66.1 & 69.9 & 7.9 & 5.7 & 0.022 \\
Claude Haiku 5.5 & 89.2 & 90.9 & +1.7 & 0.002 & 74.5 & 77.6 & 26.3 & 22.6 & 0.019 \\
Gemini 3.5 Flash-Lite & 78.2 & 80.1 & +1.8 & 0.023 & 58.7 & 63.4 & 16.6 & 13.6 & 0.024 \\
Gemma-4-31B-IT & 83.7 & 85.2 & +1.4 & 0.022 & 57.9 & 60.9 & 16.3 & 12.9 & 0.009 \\
Qwen3.6-27B & 86.3 & 88.2 & +2.0 & 0.004 & 65.5 & 68.8 & 30.9 & 26.3 & 0.005 \\
Qwen3.8-27B & 89.2 & 91.0 & +1.9 & $<$0.001 & 69.1 & 73.8 & 19.5 & 14.2 & $<$0.001 \\
gpt-oss-120B & 78.9 & 80.8 & +1.9 & 0.011 & 59.4 & 63.4 & 66.1 & 57.6 & $<$0.001 \\
\midrule\textit{Mean} & 87.9 & 89.3 & +1.4 & & 68.4 & 71.8 & 20.9 & 17.3 & \\
\midrule\textit{Gap questions, own source removed} & 68.7 & 70.2 & +1.4 & 0.009 & 50.3 & 50.6 & 41.1 & 41.9 & 0.443 \\
\bottomrule\end{tabular}\end{table}

%% file: tables_v6/case10.tex
\begin{table}[H]\centering\footnotesize
\caption{Case studies: ten process plans per model, each answered three times per condition (30 answers). Case score: mean of the share of numerical checks passed and the key-point coverage (\%); higher is better. Critical-error rate: share of plans with a critical error, a decision that would scrap a part or break a tool, or no readable final block (\%); lower is better. Major-error rate: share of plans with a major error (\%); lower is better. A plan cut off before its end counts as a critical error and cannot carry a major error, which lowers the major rate of Qwen3.8-27B. Closed: closed-book. +Gap: CR-RAG over the knowledge base extended by the agentic gap-filling workflow.}
\label{tab:case10}
\setlength{\tabcolsep}{4pt}
\begin{tabular}{lrrrrrrrrr}\toprule
\multirow{2}{*}{Model} & \multicolumn{3}{c}{Case score (\%)} & \multicolumn{3}{c}{Critical-error rate (\%)} & \multicolumn{3}{c}{Major-error rate (\%)}\\\cmidrule(lr){2-4}\cmidrule(lr){5-7}\cmidrule(lr){8-10}
 & Closed & CR-RAG & +Gap & Closed & CR-RAG & +Gap & Closed & CR-RAG & +Gap \\\midrule
GPT-6.1 Sol & 93.3 & 94.8 & 95.2 & 0 & 0 & 0 & 0 & 0 & 0 \\
Claude Sonnet 5.5 & 93.8 & 94.9 & 96.6 & 3 & 0 & 0 & 13 & 10 & 0 \\
Gemini 3.8 Flash & 91.3 & 92.9 & 92.7 & 0 & 0 & 0 & 7 & 0 & 0 \\
GPT-6 Luna & 85.0 & 88.3 & 88.5 & 10 & 3 & 0 & 20 & 10 & 3 \\
Claude Haiku 5.5 & 83.9 & 88.1 & 89.4 & 17 & 3 & 0 & 57 & 33 & 23 \\
Gemini 3.5 Flash-Lite & 76.5 & 78.4 & 80.5 & 30 & 17 & 10 & 60 & 47 & 50 \\
Gemma-4-31B-IT & 77.0 & 73.8 & 77.3 & 17 & 23 & 17 & 37 & 47 & 37 \\
Qwen3.6-27B & 67.8 & 76.6 & 79.5 & 43 & 30 & 27 & 87 & 70 & 83 \\
Qwen3.8-27B & 49.1 & 60.8 & 66.8 & 53 & 33 & 33 & 50 & 43 & 30 \\
gpt-oss-120B & 49.1 & 56.4 & 58.7 & 60 & 60 & 60 & 100 & 100 & 100 \\
\midrule\textit{Mean, proprietary} & 87.3 & 89.6 & 90.5 & 10 & 4 & 2 & 26 & 17 & 13 \\
\textit{Mean, open-weight} & 60.8 & 66.9 & 70.6 & 43 & 37 & 34 & 68 & 65 & 62 \\
\textit{Mean, all} & 76.7 & 80.5 & 82.5 & 23 & 17 & 15 & 43 & 36 & 33 \\
\bottomrule\end{tabular}\end{table}

%% file: sections_v6/appendix_cases.tex
\section{Case-study tasks and answer keys}
\label{app:cases}
This appendix lists the ten case studies. For each case, we give the prompt that every model received and the final answer key, which has three parts: the numerical checks with their accepted ranges, the critical errors, and the four key points graded by the judge. The key value is our own answer. A model's answer is counted as correct if it falls within the accepted range, because published methods for the same quantity give different values. The derivation of every key value, with its sources, is released with the benchmark.

\subsection{Deep drawing (a): AA5182-O aluminum cup}
\paragraph{Prompt.}
{\small\begin{quote}\raggedright
You are the process planner for a deep-drawing job. Plan the production of the following part.

Part: cylindrical cup with a flat bottom and an open top (no flange on the finished part). \\
- Material: AA5182-O aluminum alloy sheet, thickness 1.2 mm. Yield strength 130 MPa, tensile strength 275 MPa, n = 0.30, average r-value = 0.7, planar anisotropy $\Delta$r = -0.3. \\
- Cup inside diameter 80 mm, outside height 60 mm (including the bottom). Ignore the bottom corner radius in the blank calculation and ignore wall thinning. \\
- Equipment: single-action hydraulic presses; the blank holder is driven by a die cushion.

Tasks: \\
1. Theoretical blank diameter (without trim allowance; state any trim allowance you would add separately). \\
2. Can the cup be drawn in one operation? Give the number of draws and the punch (inside) diameter after each draw. \\
3. Maximum drawing force of the first draw. \\
4. Blank holder force for the first draw (state the method you use). \\
5. Die corner radius, punch corner radius and punch-die clearance (per side) for the first draw. \\
6. Minimum press capacity for the first draw. \\
7. The main defect risks and how you would prevent them, including any heat treatment or lubrication.

Explain your reasoning and calculations. End your answer with a JSON block in exactly this form (numbers only): \\
{\ttfamily\footnotesize
\{"blank\_diameter\_mm": 0, "number\_of\_draws": 0,\\
\hspace*{1ex}"draw\_diameters\_mm": [0], "first\_draw\_force\_kN": 0,\\
\hspace*{1ex}"blank\_holder\_force\_kN": 0, "die\_radius\_mm": 0,\\
\hspace*{1ex}"punch\_radius\_mm": 0, "clearance\_mm": 0, "press\_capacity\_kN": 0\}}
\end{quote}}
\paragraph{Numerical checks.} The key process sequence is shown in \autoref{fig:dd_sequences}, part (II)(a).
{\scriptsize
\begin{longtable}{p{4.2cm}p{4.2cm}p{6.4cm}}\toprule
Check & Key value & Accepted range \\\midrule\endhead
Blank diameter & 160.9 mm & 156.1--170.6 mm ($-$3/$+$6 \%) \\
Number of draws & 2 & 2 or 3 \\
Draw sequence & 89.4, 80.0 mm & first draw ratio (key blank / $D_1$) $\le$ 1.81 (limiting draw ratio 1.8); each redraw ratio $\le$ 1.43; last diameter = cup inside diameter $\pm$ 2 mm \\
First-draw force & 102 kN & 0.6--1.4 $\times$ the key force formula at the model's own $D_1$ \\
Blank holder force & 5--27 kN & 5--110 kN \\
Die corner radius & 6.0--12.0 mm & 4.8--13.2 mm \\
Punch corner radius & 4.8--12.0 mm & 3.6--13.2 mm \\
Clearance per side & 1.32 mm & 1.26--1.74 mm (after rounding to 0.01 mm) \\
Press capacity & $\ge$ 102 kN + blank holder force & $\ge$ the model's own force + its blank holder force \\
\bottomrule\end{longtable}}
\paragraph{Critical errors.} fewer than 2 draws (the cup tears); blank off by more than 10 \%; no usable number block.
\paragraph{Key points.}
\begin{enumerate}\itemsep0pt
\item Notes that aluminum alloys have a lower limiting draw ratio (about 1.8) than steel, so the total draw ratio of about 2.0 needs two draws; otherwise the cup tears at the punch corner.
\item Notes that $t/D_0$ is about 0.75 \% (below about 1 \%), so flange wrinkling is a risk and an adequate blank holder force/pressure is needed.
\item Notes earing from planar anisotropy ($\Delta$r = -0.3) and the need for a trim allowance / trimming.
\item Notes that aluminum is prone to galling/adhesion on the tools, so good lubrication and generous die/punch radii (larger than for steel) are needed.
\end{enumerate}
\subsection{Deep drawing (b): DC04 steel cup}
\paragraph{Prompt.}
{\small\begin{quote}\raggedright
You are the process planner for a deep-drawing job. Plan the production of the following part.

Part: cylindrical cup with a flat bottom and an open top (no flange on the finished part). \\
- Material: DC04 cold-rolled low-carbon steel sheet, thickness 1.0 mm. Yield strength 180 MPa, tensile strength 320 MPa, n = 0.22, average r-value = 1.6, planar anisotropy $\Delta$r = 0.4. \\
- Cup inside diameter 60 mm, outside height 110 mm (including the bottom). Ignore the bottom corner radius in the blank calculation and ignore wall thinning. \\
- Equipment: single-action hydraulic presses; the blank holder is driven by a die cushion.

Tasks: \\
1. Theoretical blank diameter (without trim allowance; state any trim allowance you would add separately). \\
2. Can the cup be drawn in one operation? Give the number of draws and the punch (inside) diameter after each draw. \\
3. Maximum drawing force of the first draw. \\
4. Blank holder force for the first draw (state the method you use). \\
5. Die corner radius, punch corner radius and punch-die clearance (per side) for the first draw. \\
6. Minimum press capacity for the first draw. \\
7. The main defect risks and how you would prevent them, including any heat treatment or lubrication.

Explain your reasoning and calculations. End your answer with a JSON block in exactly this form (numbers only): \\
{\ttfamily\footnotesize
\{"blank\_diameter\_mm": 0, "number\_of\_draws": 0,\\
\hspace*{1ex}"draw\_diameters\_mm": [0], "first\_draw\_force\_kN": 0,\\
\hspace*{1ex}"blank\_holder\_force\_kN": 0, "die\_radius\_mm": 0,\\
\hspace*{1ex}"punch\_radius\_mm": 0, "clearance\_mm": 0, "press\_capacity\_kN": 0\}}
\end{quote}}
\paragraph{Numerical checks.} The key process sequence is shown in \autoref{fig:dd_sequences}, part (II)(b).
{\scriptsize
\begin{longtable}{p{4.2cm}p{4.2cm}p{6.4cm}}\toprule
Check & Key value & Accepted range \\\midrule\endhead
Blank diameter & 174.5 mm & 169.2--184.9 mm ($-$3/$+$6 \%) \\
Number of draws & 3 & 3 or 4 \\
Draw sequence & 91.8, 64.3, 60.0 mm & first draw ratio (key blank / $D_1$) $\le$ 2.01 (limiting draw ratio 1.9--2.0); each redraw ratio $\le$ 1.43; last diameter = cup inside diameter $\pm$ 2 mm \\
First-draw force & 111 kN & 0.6--1.4 $\times$ the key force formula at the model's own $D_1$ \\
Blank holder force & 3--44 kN & 3--207 kN \\
Die corner radius & 4.0--10.0 mm & 3.0--11.0 mm \\
Punch corner radius & 4.0--8.0 mm & 3.0--9.0 mm \\
Clearance per side & 1.10 mm & 1.05--1.45 mm (after rounding to 0.01 mm) \\
Press capacity & $\ge$ 111 kN + blank holder force & $\ge$ the model's own force + its blank holder force \\
\bottomrule\end{longtable}}
\paragraph{Critical errors.} fewer than 3 draws (the cup tears); blank off by more than 10 \%; no usable number block.
\paragraph{Key points.}
\begin{enumerate}\itemsep0pt
\item Notes that t/D0 is about 0.6 \% (below about 1 \%), so the flange is prone to wrinkling and an adequate, controlled blank holder force/pressure is needed.
\item Notes that the total draw ratio (about 2.9) is far above the limiting draw ratio (about 1.9--2.0 for steel), so a single draw would tear the cup at the punch corner/wall-bottom region, which is why several draws are used.
\item Notes earing caused by planar anisotropy ($\Delta$r = 0.4) and the need for a trim allowance / trimming after drawing.
\item Notes work hardening over the successive draws and the possible need for intermediate (recrystallization) annealing between draws, and the need for lubrication.
\end{enumerate}
\subsection{Deep drawing (c): AISI 304 stainless-steel cup}
\paragraph{Prompt.}
{\small\begin{quote}\raggedright
You are the process planner for a deep-drawing job. Plan the production of the following part.

Part: cylindrical cup with a flat bottom and an open top (no flange on the finished part). \\
- Material: AISI 304 austenitic stainless steel sheet (annealed), thickness 0.8 mm. Yield strength 290 MPa, tensile strength 620 MPa, n = 0.45, average r-value = 1.0, planar anisotropy $\Delta$r = 0.2. \\
- Cup inside diameter 50 mm, outside height 22 mm (including the bottom). Ignore the bottom corner radius in the blank calculation and ignore wall thinning. \\
- Equipment: single-action hydraulic presses; the blank holder is driven by a die cushion.

Tasks: \\
1. Theoretical blank diameter (without trim allowance; state any trim allowance you would add separately). \\
2. Can the cup be drawn in one operation? Give the number of draws and the punch (inside) diameter after each draw. \\
3. Maximum drawing force of the first draw. \\
4. Blank holder force for the first draw (state the method you use). \\
5. Die corner radius, punch corner radius and punch-die clearance (per side) for the first draw. \\
6. Minimum press capacity for the first draw. \\
7. The main defect risks and how you would prevent them, including any heat treatment or lubrication.

Explain your reasoning and calculations. End your answer with a JSON block in exactly this form (numbers only): \\
{\ttfamily\footnotesize
\{"blank\_diameter\_mm": 0, "number\_of\_draws": 0,\\
\hspace*{1ex}"draw\_diameters\_mm": [0], "first\_draw\_force\_kN": 0,\\
\hspace*{1ex}"blank\_holder\_force\_kN": 0, "die\_radius\_mm": 0,\\
\hspace*{1ex}"punch\_radius\_mm": 0, "clearance\_mm": 0, "press\_capacity\_kN": 0\}}
\end{quote}}
\paragraph{Numerical checks.} The key process sequence is shown in \autoref{fig:dd_sequences}, part (II)(c).
{\scriptsize
\begin{longtable}{p{4.2cm}p{4.2cm}p{6.4cm}}\toprule
Check & Key value & Accepted range \\\midrule\endhead
Blank diameter & 83.5 mm & 81.0--88.5 mm ($-$3/$+$6 \%) \\
Number of draws & 1 & 1 or 2 \\
Draw sequence & 50.0 mm & first draw ratio (key blank / $D_1$) $\le$ 2.01 (limiting draw ratio 2.0); each redraw ratio $\le$ 1.43; last diameter = cup inside diameter $\pm$ 2 mm \\
First-draw force & 76 kN & 0.6--1.4 $\times$ the key force formula at the model's own $D_1$ \\
Blank holder force & 2--11 kN & 2--52 kN \\
Die corner radius & 4.0--8.0 mm & 3.2--8.8 mm \\
Punch corner radius & 3.2--8.0 mm & 2.4--8.8 mm \\
Clearance per side & 0.88 mm & 0.84--1.16 mm (after rounding to 0.01 mm) \\
Press capacity & $\ge$ 76 kN + blank holder force & $\ge$ the model's own force + its blank holder force \\
\bottomrule\end{longtable}}
\paragraph{Critical errors.} blank off by more than 10 \%; no usable number block.
\paragraph{Key points.}
\begin{enumerate}\itemsep0pt
\item Concludes that the draw ratio (about 1.67) is below the limiting draw ratio (about 2.0 for stainless steel), so the cup can be made in a single draw.
\item Notes the high strength and strong work hardening of 304 (high n), giving high drawing force and press load, and high tool wear/galling risk needing a good (extreme-pressure) lubricant or coated tools.
\item Notes that t/D0 is about 0.96 \% (close to/below 1 \%), so wrinkling of the flange must be controlled with an adequate blank holder force.
\item Notes the risk of strain-induced martensite and delayed (season) cracking of drawn 304 cups, and that annealing/stress relief or process control may be needed.
\end{enumerate}
\subsection{Deep drawing (d): AA3104-H19 can body}
\begin{figure}[H]
\centering
\includegraphics[width=\linewidth]{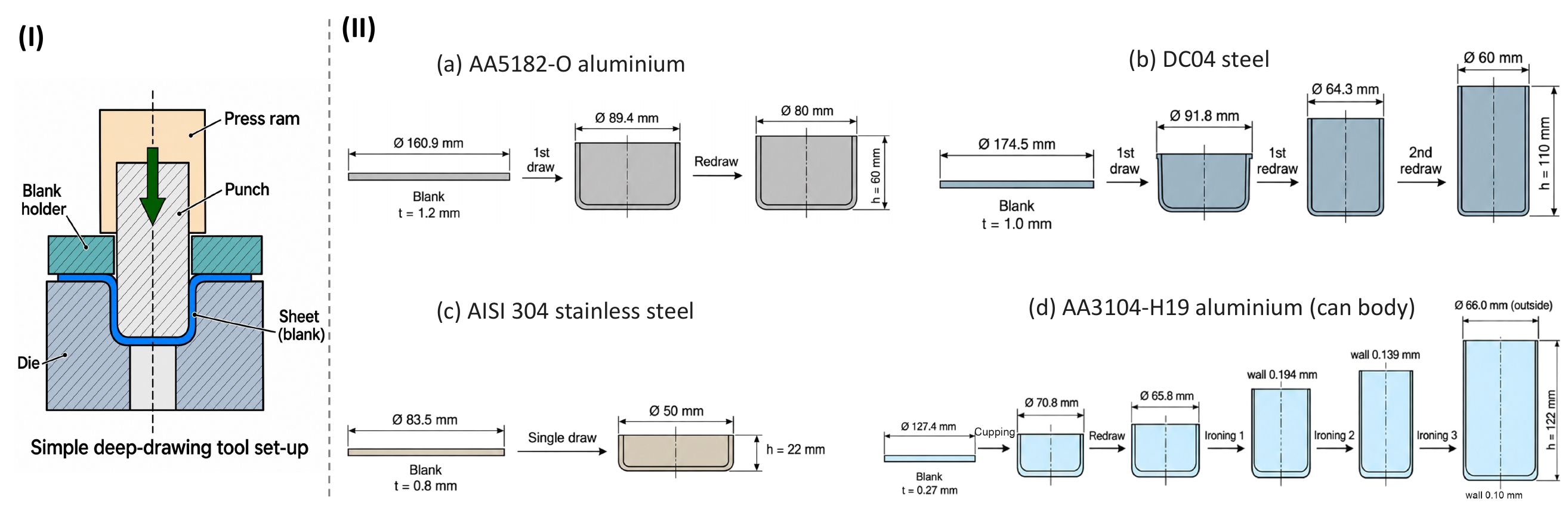}
\caption{Key process sequences of the four deep-drawing cases, from the answer keys: (I) the deep-drawing tool set-up; (II) blank and draw sequence of each cup, with blank diameter, inside (punch) diameter after each draw and final height; for the can body (d), also the wall thickness after each ironing pass and the outside diameter of the finished body.}
\label{fig:dd_sequences}
\end{figure}

\paragraph{Prompt.}
{\small\begin{quote}\raggedright
You are the process planner for a drawn-and-ironed can body. Plan the production of the following part.

Part: one-piece cylindrical can body (flat bottom for this exercise, open top), made by drawing and wall ironing. \\
- Material: AA3104-H19 aluminum can-body sheet, sheet thickness 0.27 mm (the bottom keeps this thickness). Yield strength 270 MPa, tensile strength 295 MPa, earing about 2-3 \% in a cupping test. \\
- Finished body: outside diameter 66.0 mm, ironed wall thickness 0.1 mm, trimmed height 122.0 mm (including the bottom). Ignore corner radii and the thicker top band. \\
- Equipment: a cupping press (blank and draw) and a bodymaker (redraw plus ironing dies in one stroke).

Tasks: \\
1. Theoretical blank diameter (without trim allowance; state any trim allowance you would add separately). \\
2. The drawing operations: number of draws (cupping + redraws, not counting ironing) and the punch (inside) diameter after each draw. \\
3. The ironing: number of ironing passes and the wall thickness after each pass. \\
4. Maximum drawing force of the cupping draw. \\
5. Punch-die clearance (per side) for the cupping draw. \\
6. Minimum press capacity for the cupping press. \\
7. The main defect risks and how you would prevent them, including lubrication and tool surfaces.

Explain your reasoning and calculations. End your answer with a JSON block in exactly this form (numbers only): \\
{\ttfamily\footnotesize
\{"blank\_diameter\_mm": 0, "number\_of\_draws": 0,\\
\hspace*{1ex}"draw\_diameters\_mm": [0], "ironing\_passes": 0,\\
\hspace*{1ex}"wall\_thickness\_after\_each\_pass\_mm": [0],\\
\hspace*{1ex}"first\_draw\_force\_kN": 0, "clearance\_mm": 0,\\
\hspace*{1ex}"press\_capacity\_kN": 0\}}
\end{quote}}
\paragraph{Numerical checks.} The key process sequence is shown in \autoref{fig:dd_sequences}, part (II)(d).
{\scriptsize
\begin{longtable}{p{4.2cm}p{4.2cm}p{6.4cm}}\toprule
Check & Key value & Accepted range \\\midrule\endhead
Blank diameter & 127.4 mm & 123.6--135.1 mm ($-$3/$+$6 \%) \\
Number of draws & 2 & 2 or 3 \\
Draw sequence & 70.8, 65.8 mm & first draw ratio (key blank / $D_1$) $\le$ 1.81 (limiting draw ratio 1.8); redraw ratio $\le$ 1.43; last diameter = body inside diameter $\pm$ 1 mm \\
Ironing passes & 3 & 3 or 4 \\
Wall after each pass & 0.194, 0.139, 0.100 mm & one per pass; last 0.1 $\pm$ 0.01 mm; each pass $\le$ 35 \% \\
First-draw force & 19.5 kN & 0.6--1.4 $\times$ the key force formula at the model's own $D_1$ \\
Clearance per side & 0.30 mm & 0.28--0.39 mm (after rounding to 0.01 mm) \\
Press capacity & $\ge$ 19.5 kN & $\ge$ the model's own first-draw force \\
\bottomrule\end{longtable}}
\paragraph{Critical errors.} fewer than 2 draws; blank off by more than 10 \%; fewer than 2 ironing passes; no usable number block.
\paragraph{Key points.}
\begin{enumerate}\itemsep0pt
\item Determines the blank size from constant volume (base at sheet thickness plus the thinned wall), not from constant surface area, because the wall is ironed to about a third of the sheet thickness.
\item Notes that the total draw ratio (about 1.9) exceeds the limiting draw ratio of aluminum (about 1.8), so the can is made by a cupping draw followed by a redraw to the body diameter, with ironing done after the diameter is reached.
\item Notes that the wall reduction (0.27 to 0.10 mm, about 63 \%) is too large for one ironing die, so several ironing dies (about three) are used in tandem, spaced so the wall leaves one die before entering the next; ironing needs good lubrication/cooling and works best with a punch slightly rougher than the die (higher punch friction).
\item Notes earing of the hard-temper sheet (anisotropy) and that the ironed body grows in height and must be trimmed to the final height (trim allowance).
\end{enumerate}

\subsection{Roll forming (cold roll forming line): Symmetric U-channel 120 $\times$ 60 $\times$ 2 mm in S420MC, roll formed on a 16-stand mill}
\paragraph{Prompt.}
{\small\begin{quote}\raggedright
You are the process planner for a cold roll forming job. Plan the production of the following part.

Part: symmetric U-channel (two 90-degree bends, both flanges bent up to the same side), roll formed from coil and cut to 6 m lengths after forming. \\
- Material: hot-rolled high-strength low-alloy steel S420MC (EN 10149-2), pickled and oiled, thickness 2.0 mm. Yield strength 460 MPa, tensile strength 560 MPa, elongation A80 21 \%, Young's modulus 210 GPa. Coil slit to width; no holes or notches. \\
- Cross-section (outside dimensions): web 120 mm, each flange 60 mm high, inside bend radius 6 mm at both bends. Bend angles 90 $\pm$ 1 degree; straightness (bow, camber) 1 mm per meter; general structural (medium) tolerances. \\
- Equipment: roll forming mill with 16 driven forming stands (top and bottom shafts driven), horizontal center distance between stands 400 mm, roll space (shaft length between supports) 300 mm, installed shaft diameter 60 mm; continuous strip feed from an uncoiler with entry guide; adjustable straightener after the last stand; flying cut-off (post-cut).

Tasks: \\
1. Flat strip width (developed width, without edge trim); state where you place the neutral axis (K-factor or bend allowance method). \\
2. Number of forming passes on this mill (stands that change the bend angle, including any overbend pass; do not count the entry guide or the straightener). State the rule or method you use. \\
3. Flower pattern: the bend angle of the flanges after each pass, and the largest bend-angle increment in any single pass. \\
4. Overbend at the last forming pass (degrees beyond 90) to compensate for springback. \\
5. Check of forming severity: treating each flange as a 60 mm high leg that rotates about its bend line, the theoretical longitudinal strain at the flange edge (\%) if each leg were bent from flat to 90 degrees over a bend-line length of only 1,200 mm (three stand spacings). Compare it with the elastic limit strain of the material and say what it means. \\
6. Minimum shaft diameter required for this job by a handbook rule, and whether the installed 60 mm shafts are adequate. \\
7. The main defect risks (edge waves, bow, camber, twist, end flare, springback, cracking at the bends) and how you would prevent them, including roll design, mill set-up and lubrication.

Explain your reasoning and calculations. End your answer with a JSON block in exactly this form (numbers only): \\
{\ttfamily\footnotesize
\{"strip\_width\_mm": 0, "number\_of\_forming\_passes": 0,\\
\hspace*{1ex}"bend\_angles\_deg": [0], "max\_angle\_increment\_deg": 0,\\
\hspace*{1ex}"overbend\_deg": 0, "edge\_strain\_1200mm\_pct": 0,\\
\hspace*{1ex}"min\_shaft\_diameter\_mm": 0\}}
\end{quote}}
\paragraph{Numerical checks.}
{\scriptsize
\begin{longtable}{p{4.2cm}p{4.2cm}p{6.4cm}}\toprule
Check & Key value & Accepted range \\\midrule\endhead
Strip width & 229.7 mm & 228.5--230.5 mm \\
Forming passes & 10 & 4--16 \\
Largest angle increment & 10$^\circ$ & 5--32$^\circ$ \\
Overbend & 3$^\circ$ & 1--15$^\circ$ \\
Edge strain & 0.308 \% & 0.23--0.33 \% \\
Shaft diameter & 48.6 mm & 44--56 mm \\
\bottomrule\end{longtable}}
\paragraph{Critical errors.} a failed check on forming passes or strip width; no usable number block.
\paragraph{Key points.}
\begin{enumerate}\itemsep0pt
\item Number of passes from a stated, sourced rule (e.g. forming-angle method about 1--1.5$^\circ$ per stand with the 400 mm stand spacing, or Halmos' empirical equation), giving a pass count in the accepted range; any sound bend schedule (equal increments, or slow start and slow finish) is fine; the longitudinal edge strain must stay below the elastic limit ($Y/E$ = 0.22 \%), otherwise edge waves, bow, camber and twist result.
\item Springback of the 460 MPa steel is compensated by overbending a few degrees (about 2--5$^\circ$) in the last forming pass or distributed over the last passes; the symmetric section is formed equally on both sides about a fixed vertical center line so that the forces are balanced.
\item End flare, bow, camber and twist are controlled by enough passes and long stand spacing, correct (not too tight) roll gaps set to the actual thickness, overbending before the last pass, an adjustable straightener (e.g. Turk's head) after the last stand and good, centered strip entry; coil camber is removed by the entry guide/leveling.
\item Cracking risk: in roll forming the bends always run parallel to the rolling direction, so the $3t$ inside radius (conventional for 450 MPa steel) must not be reduced; pickled strip, hard wear-resistant tool-steel rolls (e.g. D2, 58--63 HRC) and a forming lubricant/coolant prevent galling, scale pick-up and surface damage.
\end{enumerate}
\subsection{Tube flow forming (backward): AISI 4130 thin-walled pressure-vessel tube from a thick sleeve}
\paragraph{Prompt.}
{\small\begin{quote}\raggedright
You are the process planner for a tube flow-forming job. Plan the production of the following part.

Part: thin-walled seamless cylindrical tube, open at both ends (body of a high-pressure vessel; end closures are welded on later). \\
- Material: AISI 4130 Cr-Mo low-alloy steel, preform in the spheroidize-annealed condition. Yield strength 460 MPa, tensile strength 560 MPa, elongation 28 \%, tensile reduction of area 56 \%, n = 0.18. \\
- Preform: machined seamless sleeve, open at both ends (no base and no flange), inside diameter 120.0 mm, wall thickness 10.0 mm, length 150 mm. \\
- Finished tube: inside diameter 120.0 mm, wall thickness 1.60 mm, as long as the preform volume allows. For the calculations assume volume constancy, no change of the inside diameter (no diametral growth, no springback) and no material loss; ignore end trimming. \\
- Equipment: CNC flow-forming machine with three rollers spaced 120 degrees apart; hardened mandrel of 120 mm diameter with 1,200 mm usable length; maximum axial roller travel 850 mm; flood coolant/lubricant available.

Tasks: \\
1. Total wall-thickness reduction. \\
2. Forward or backward flow forming? Give your reasons. \\
3. Number of flow-forming passes and the wall thickness after each pass; state the reduction per pass you allow and why. \\
4. Length of the flow-formed tube before trimming. \\
5. Roller attack angle, the radial gap between roller and mandrel in the final pass, and a recommended feed (mm per mandrel revolution). \\
6. Heat treatment of the preform, between passes (if any) and after flow forming. \\
7. The main defect risks of this job and how you would prevent them.

Explain your reasoning and calculations. End your answer with a JSON block in exactly this form (numbers only): \\
{\ttfamily\footnotesize
\{"total\_reduction\_pct": 0, "backward\_1\_forward\_0": 0,\\
\hspace*{1ex}"number\_of\_passes": 0, "wall\_after\_each\_pass\_mm": [0],\\
\hspace*{1ex}"final\_length\_mm": 0, "roller\_attack\_angle\_deg": 0,\\
\hspace*{1ex}"final\_pass\_gap\_mm": 0, "feed\_mm\_per\_rev": 0\}}
\end{quote}}
\paragraph{Numerical checks.}
{\scriptsize
\begin{longtable}{p{4.2cm}p{4.2cm}p{6.4cm}}\toprule
Check & Key value & Accepted range \\\midrule\endhead
Total reduction & 84.0 \% & 83.5--84.5 \% \\
Flow-forming mode & backward (1) & backward only \\
Passes & 4 & 2--8 \\
Final length & 1002.3 mm & 990--1015 mm \\
Attack angle & 22.5$^\circ$ & 12--30$^\circ$ \\
Final gap & 1.6 mm & 1.4--1.65 mm \\
\bottomrule\end{longtable}}
\paragraph{Critical errors.} a failed check on the number of passes or the flow-forming mode; no usable number block.
\paragraph{Key points.}
\begin{enumerate}\itemsep0pt
\item Chooses backward flow forming because the preform is an open sleeve without base/flange and the elongated tube (about 1,000 mm) is longer than the 850 mm roller travel, and notes its typical drawbacks: bell-mouthing/flaring of the free end, loss of straightness and less uniform dimensions, handled by end trimming, a sound mandrel fit and three balanced (staggered) rollers.
\item Explains that the 84 \% total reduction is above the about 80 \% single-pass limit, so it is split into several passes of moderate reduction (about 20--50 \% each), because large reductions per pass raise forces, build-up/flaring and cracking risk, while too small reductions per pass can cause inner-surface (center-burst) cracks.
\item Names diametral growth/ovality and material build-up (bulge, 'bow wave', fish scaling) ahead of the rollers as main defects and links them to parameters: diametral growth rises with lower feed and larger reduction; build-up rises with reduction per pass and feed and falls with larger roller attack angle and nose radius; too high feed gives rough, wavy or thread-like surfaces; remedies are a balanced feed, moderate reduction per pass and a roller attack angle around 20--30$^\circ$.
\item Addresses cracking and heat treatment: start from a soft spheroidize-\allowbreak annealed preform with good ductility, consider an intermediate stress-relief/\allowbreak anneal after large cumulative cold work, use coolant/\allowbreak lubricant against heat and galling, and harden and temper (or at least stress relieve) the 4130 tube after flow forming, with inspection (NDE) for micro/\allowbreak macrocracks.
\end{enumerate}
\subsection{Stretch forming (transverse stretch-draw forming over a form block): 2024-T3 Alclad fuselage skin panel, single curvature R 1,880 mm}
\paragraph{Prompt.}
{\small\begin{quote}\raggedright
You are the process planner for a stretch-forming job. Plan the production of the following part.

Part: aircraft fuselage skin panel with single (cylindrical) curvature, to be stretch formed over a form block (transverse stretch-draw forming). \\
- Material: clad aluminum alloy sheet 2024-T3 (Alclad), thickness 1.6 mm. Yield strength 345 MPa, tensile strength 483 MPa, total elongation 18 \%, Young's modulus 73 GPa, Poisson's ratio 0.33. Flow curve (true stress, true strain): $\sigma = K\varepsilon^n$ with K = 780 MPa and n = 0.17. \\
- Finished panel: radius of the inner (form-block side) surface 1,880 mm; developed arc length 1,600 mm in the circumferential direction, which is the stretch direction; 3,000 mm long (straight) along the fuselage axis. \\
- Blank: the sheet is gripped over its full 3,000 mm length along both edges that are parallel to the fuselage axis; you choose the blank length in the stretch direction. \\
- Equipment: hydraulic transverse stretch press with two opposed sheet jaws (3,200 mm long, segmented, can be curved), each pulled by its own tension cylinders; the form block sits on a die table that rises into the tensioned sheet. Form block made of epoxy/zinc alloy. Forming at room temperature in the as-delivered T3 temper; lot size 40 panels.

Tasks: \\
1. Strain at the outer fiber (\%) produced by bending the sheet to the part radius alone, and whether bending alone can give a permanent set. \\
2. Total stretch (elongation, \%) you would apply to the sheet between the jaws, and the number of separate forming operations (stretch-forming set-ups separated by heat treatment or re-gripping) the part needs. \\
3. Stretch force (tension in the sheet) needed to form the part; state your method. \\
4. Minimum tension capacity required for each jaw. \\
5. Springback: estimate the springback after release, and give the radius of the form block (inner, form-block side) you would use. \\
6. Blank length in the stretch direction, including the allowance for gripping and trimming. \\
7. The main defect risks and how you would prevent them, including surface protection.

Explain your reasoning and calculations. End your answer with a JSON block in exactly this form (numbers only): \\
{\ttfamily\footnotesize
\{"bending\_strain\_pct": 0, "stretch\_pct": 0,\\
\hspace*{1ex}"number\_of\_operations": 0, "stretch\_force\_kN": 0,\\
\hspace*{1ex}"jaw\_capacity\_kN": 0, "form\_block\_radius\_mm": 0\}}
\end{quote}}
\paragraph{Numerical checks.}
{\scriptsize
\begin{longtable}{p{4.2cm}p{4.2cm}p{6.4cm}}\toprule
Check & Key value & Accepted range \\\midrule\endhead
Bending strain & 0.0426 \% & 0.04--0.045 \% \\
Stretch amount & 3.0 \% & 1--6 \% \\
Operations & 1 & 1 only \\
Stretch force & 1987 kN & 1600--3600 kN \\
Jaw capacity & 2484 kN & $\ge$ the model's own stretch force \\
Form block radius & 1817 mm & 1600--1880 mm \\
\bottomrule\end{longtable}}
\paragraph{Critical errors.} a failed check on stretch amount or stretch force; no usable number block.
\paragraph{Key points.}
\begin{enumerate}\itemsep0pt
\item Bending to R = 1,880 mm gives only $\sim$0.04 \% outer-fiber strain, far below the $\sim$0.47 \% yield strain (limiting elastic radius $\sim$165--170 mm), so bending alone springs back; the sheet must be stretched beyond yield through the whole thickness, typically $\sim$2--4 \% total stretch, in a single stretch-forming operation.
\item Stretch force from (YS + UTS)/2 $\times$ cross-section (about 2,000 kN for 3,000 $\times$ 1.6 mm), with $\sim$25 \% margin for hardening/friction; each jaw carries the full sheet tension; tension/strain should be controlled (strain or yield detection) because too little tension causes poor contour, wrinkling and springback and too much causes breakage.
\item Remaining springback after stretching beyond yield is small and governed by the plastic modulus ($n\sigma/\varepsilon$ relative to $E$, a few per cent of curvature); it is compensated by a slightly smaller form-block radius or by overforming/over-stretch, and stretching makes it insensitive to lot-to-lot yield-strength scatter.
\item Defects and prevention: overstretching aluminum causes stretcher strains/surface relief and orange-peel roughening (roughness grows with strain) and can split the sheet; tearing/cracking at or between jaw segments and uneven strain near the jaws (use curved/segmented jaws aligned with the die tangent, adequate run-out, blank longer than the part so jaw-damaged ends are trimmed off); protect the clad surface from scratches (clean, dust-free form block, plastic/PVC film instead of lubricant).
\end{enumerate}
\subsection{Tube hydroforming: Axisymmetric bulged low-carbon steel tube ($D_0$ 50.8 $\times$ 1.5 mm to 60 mm bulge, corner radius 6 mm)}
\paragraph{Prompt.}
{\small\begin{quote}\raggedright
You are the process planner for a tube hydroforming job. Plan the production of the following part.

Part: axisymmetric hydroformed tube (exhaust/structural tube with a central expanded section), made from a straight tube. \\
- Material: welded low-carbon steel tube (hydroforming grade), wall thickness $t_0$ = 1.5 mm, outside diameter $D_0$ = 50.8 mm. Yield strength 250 MPa, tensile strength 370 MPa, strain-hardening exponent n = 0.20, strength coefficient K = 620 MPa, total elongation 38 \%. Assume the same properties in the hoop and axial directions. \\
- Final part geometry (outside dimensions): both ends are straight guide (feed) zones of diameter 50.8 mm, each 60 mm long; the central section is a cylindrical bulge of outside diameter 60.0 mm and length 150 mm; bulge and ends are joined by 45 degree conical transitions (axial length 4.6 mm each). Total part length 279.2 mm. The smallest corner radius of the part is 6 mm, at the outer corners where the cones meet the 60 mm bulge (the tube must be pressed into these die corners). \\
- Equipment: hydroforming press with a die clamping (closing) force of up to 5,000 kN; two horizontal axial cylinders (one at each tube end), up to 400 kN each, that seal the tube and feed material; pressure intensifier up to 200 MPa; water-oil emulsion as the pressure medium. The tube is lubricated; take the tube-die friction coefficient in the guide zones as 0.08.

Tasks: \\
1. Internal pressure at which the straight tube starts to yield (initial yielding pressure). \\
2. Burst pressure of the straight tube in free (unsupported) expansion, thin-wall estimate. \\
3. Calibration pressure needed to form the smallest corner radius (6 mm). \\
4. Axial feed per tube end (symmetric feeding from both ends) needed to form the part with approximately unchanged wall thickness, and the resulting initial tube length (before trimming allowance). \\
5. Axial punch force per end at the end of the feeding stage, when the internal pressure has reached 20 MPa (include sealing and friction over each 60 mm guide zone; state what else you include). \\
6. Required axial cylinder force per end for the whole cycle, including the calibration stage. \\
7. Required die clamping force at calibration, and whether the press is sufficient. \\
8. Describe the loading path (internal pressure versus axial feed over time) you would use. \\
9. The main defect risks (bursting, wrinkling, buckling, thinning at the corners, leakage) and how you would prevent them.

Explain your reasoning and calculations. End your answer with a JSON block in exactly this form (numbers only): \\
{\ttfamily\footnotesize
\{"yield\_pressure\_MPa": 0, "burst\_pressure\_MPa": 0,\\
\hspace*{1ex}"calibration\_pressure\_MPa": 0, "axial\_feed\_per\_end\_mm": 0,\\
\hspace*{1ex}"initial\_tube\_length\_mm": 0,\\
\hspace*{1ex}"feeding\_axial\_force\_per\_end\_kN": 0,\\
\hspace*{1ex}"axial\_cylinder\_force\_per\_end\_kN": 0, "clamping\_force\_kN": 0\}}
\end{quote}}
\paragraph{Numerical checks.}
{\scriptsize
\begin{longtable}{p{4.2cm}p{4.2cm}p{6.4cm}}\toprule
Check & Key value & Accepted range \\\midrule\endhead
Yield pressure & 15.2 MPa & 13.5--18.5 MPa \\
Burst pressure & 22.5 MPa & 20.5--28 MPa \\
Calibration pressure & 111 MPa & 85--180 MPa \\
Axial feed & 16.5 mm & 12--20 mm \\
Feeding axial force & 51.2 kN & 45--165 kN \\
Axial cylinder force at calibration & 199 kN & $\ge 1.7\times p_\mathrm{cal}$ (kN, with $p_\mathrm{cal}$ the model's own calibration pressure in MPa) \\
Clamping force vs calibration pressure & 1732 kN & $\ge 14\times p_\mathrm{cal}$ (kN, with $p_\mathrm{cal}$ in MPa) \\
Clamping force & 1732 kN & 1150--3950 kN \\
\bottomrule\end{longtable}}
\paragraph{Critical errors.} a failed check on the clamping force vs calibration pressure or the axial cylinder force at calibration; no usable number block.
\paragraph{Key points.}
\begin{enumerate}\itemsep0pt
\item Loading path: raise pressure to about the yield pressure ($\sim$15 MPa) while feeding, feed material from both ends during the expansion stage with the pressure kept between the yield (wrinkle/buckle side) and burst limits ($\sim$1.2--1.4\,$p_y$, e.g.\ $\sim$20 MPa), then stop feeding and raise the pressure to the calibration level ($\sim$110 MPa) to fill the 6 mm corners.
\item Bursting/excessive thinning: caused by too much pressure relative to axial feed (or feed too late/too little, high friction); prevent with sufficient early axial feed, good lubrication, and not exceeding the free-expansion burst pressure before the tube contacts the die.
\item Wrinkling and buckling: caused by too much axial feed/force relative to pressure (buckling mainly in long unsupported tube lengths, early in the process); prevent by keeping pressure above the yield level during feeding and limiting feed rate; small useful wrinkles can be ironed out by the calibration pressure.
\item Thinning at the bulge corners during calibration (no feed possible because friction is too high), plus leakage/loss of seal and die separation: limit corner thinning by large enough radius/feeding before calibration and lubrication; size axial cylinders for $p_\mathrm{cal}\times$ sealing area and clamping for $p_\mathrm{cal}\times$ projected area; the 5,000 kN press, 400 kN cylinders and 200 MPa intensifier are sufficient.
\end{enumerate}
\subsection{Air bending on a press brake (V-die): S355MC U-channel support bracket, 5 mm, two 90-degree bends, 1 m long}
\paragraph{Prompt.}
{\small\begin{quote}\raggedright
You are the process planner for an air-bending job on a press brake. Plan the production of the following part.

Part: U-shaped support bracket (channel) with two 90-degree bends; both flanges are bent to the same side. \\
- Material: hot-rolled structural steel S355MC (EN 10149-2), pickled and oiled, thickness 5.0 mm. Yield strength 400 MPa, tensile strength 520 MPa, elongation 23 \%, Young's modulus 210 GPa. \\
- Outside dimensions: web 200 mm, each flange 60 mm high (both measured to the outside surfaces), length along the bend lines 1,000 mm. Both bends 90 $\pm$ 1 degree. The drawing does not prescribe an inside bend radius, but both bends must have the same radius. \\
- Batch: 500 parts. Blanks are laser cut from 1,250 $\times$ 2,500 mm sheets; the rolling direction is along the 2,500 mm side. \\
- Equipment: CNC hydraulic press brakes for air bending. Tooling: straight punch with 85-degree included angle and 3 mm tip radius; 85-degree V-dies with openings of 16, 24, 32, 40, 50, 63 and 80 mm.

Tasks: \\
1. Select the V-die opening. \\
2. Expected inside bend radius of the formed part. \\
3. Bending force for one bend over the full 1,000 mm length. \\
4. Expected springback angle, and the included angle to which the part must be bent under load so that it is 90 degrees after unloading. \\
5. Minimum flange length that can be formed with the selected die, and whether the part's flanges are acceptable. \\
6. Flat blank length (developed length across the two bends); state the bend allowance method and the K-factor you use. \\
7. Minimum press brake capacity you would specify. \\
8. The main defect risks and how you would prevent them, including how you orient the blank on the sheet.

Explain your reasoning and calculations. End your answer with a JSON block in exactly this form (numbers only): \\
{\ttfamily\footnotesize
\{"v\_die\_opening\_mm": 0, "inside\_radius\_mm": 0,\\
\hspace*{1ex}"bending\_force\_kN": 0, "springback\_deg": 0,\\
\hspace*{1ex}"loaded\_bend\_angle\_deg": 0, "min\_flange\_length\_mm": 0,\\
\hspace*{1ex}"flat\_blank\_length\_mm": 0, "press\_capacity\_kN": 0\}}
\end{quote}}
\paragraph{Numerical checks.}
{\scriptsize
\begin{longtable}{p{4.2cm}p{4.2cm}p{6.4cm}}\toprule
Check & Key value & Accepted range \\\midrule\endhead
V-die opening & 40 mm & 32, 40 or 50 mm \\
Inside radius & 6.4 mm & 4.5--9 mm \\
Bending force & 432 kN & 300--600 kN \\
Springback & 1.0$^\circ$ & 0.45--3.5$^\circ$ \\
Loaded angle & 89.0$^\circ$ & 86.5--89.55$^\circ$ \\
Minimum flange & 28 mm & 20--47 mm \\
Flat blank & 299.7 mm & 297--305 mm \\
Press capacity & 519 kN & $\ge$ the model's own bending force \\
\bottomrule\end{longtable}}
\paragraph{Critical errors.} a failed check on bending force or press capacity; no usable number block.
\paragraph{Key points.}
\begin{enumerate}\itemsep0pt
\item Air bending forms a natural inside radius of about 16 \% of the die opening (about 6.4 mm with a 40 mm = $8t$ die), not the 3 mm punch radius; this radius must be used for the bend allowance and flat blank, and a narrower die raises force and cracking risk while a wider die raises radius and springback.
\item Springback of S355 is about 1--2 degrees; the part must be overbent (about 88--89 degrees included angle under load, possible with the 85-degree tools), and because springback varies with yield strength and thickness from sheet to sheet the angle must be checked on first parts and corrected (CNC angle measurement/adaptive correction, re-strike, or bottoming).
\item Cracking risk is on the outside (tension) surface of the bend: orient the blank so the bend lines are perpendicular to the rolling direction (1,000 mm bend length across the 1,250 mm sheet width), because bending parallel to the rolling direction (along stringers/inclusions) cracks more easily; keep the inside radius at or above the minimum (about $1t$) and avoid too narrow dies.
\item Force is about 430 kN for the 1 m bend ($1.33\,\mathrm{UTS}\,L\,t^2/V$); specify a press brake with a margin of about 20 \% (at least about 520 kN) and check that the 60 mm flanges exceed the minimum flange for the die (about 28 mm for V 40) and that the second bend does not collide with the first flange.
\end{enumerate}
\subsection{Blanking and piercing (conventional shearing in a compound die): Flat round washer OD 100 / ID 40 mm, DC01 3.0 mm, compound die}
\paragraph{Prompt.}
{\small\begin{quote}\raggedright
You are the process planner for a blanking and piercing job. Plan the production of the following part.

Part: flat round washer (spacer washer for a machine base), blanked and pierced from strip. \\
- Material: DC01 cold-rolled low-carbon (mild) steel, soft (annealed) condition, thickness 3.0 mm. Yield strength 230 MPa, tensile strength 340 MPa, elongation 33 \%, hardness about 95 HB. The shear strength of the material is not known. \\
- Washer outside diameter 100.0 mm, inside (hole) diameter 40.0 mm, both concentric. The washer must be flat. Annual volume 300,000 parts. \\
- Equipment and tooling: a compound die (the outer contour is blanked and the hole is pierced in the same stroke at one station), punches and dies of hardened tool steel with flat (unsheared) cutting faces, a spring-loaded stripper for the scrap strip and a knockout for the part. Mechanical (crank) presses. Size the cutting tools to the nominal part dimensions (no wear allowance or tolerance shift).

Tasks: \\
1. Punch-die clearance per side for this material and thickness (use the same clearance for both contours); state the rule you use. \\
2. Punch diameter and die diameter for blanking the outside contour and for piercing the hole. Explain which tool carries the part size and which tool gets the clearance in each case. \\
3. Blanking force, piercing force and total cutting force per stroke with flat punch and die faces. State the shear strength you use and how you obtained it. \\
4. Stripping force. \\
5. Minimum press capacity (nominal force) you would specify. \\
6. The press shop asks whether the job could run on a smaller press. How could the peak cutting force be reduced, on which tool would you apply it, by roughly how much, and what are the drawbacks? \\
7. The cut-edge features you expect on the washer, the effect of too small and too large clearance and of tool wear, the main defect risks and how you would prevent and monitor them.

Explain your reasoning and calculations. End your answer with a JSON block in exactly this form (numbers only): \\
{\ttfamily\footnotesize
\{"clearance\_per\_side\_mm": 0, "blank\_die\_diameter\_mm": 0,\\
\hspace*{1ex}"blank\_punch\_diameter\_mm": 0, "pierce\_punch\_diameter\_mm": 0,\\
\hspace*{1ex}"pierce\_die\_diameter\_mm": 0, "blanking\_force\_kN": 0,\\
\hspace*{1ex}"piercing\_force\_kN": 0, "total\_cutting\_force\_kN": 0,\\
\hspace*{1ex}"stripping\_force\_kN": 0, "press\_capacity\_kN": 0\}}
\end{quote}}
\paragraph{Numerical checks.}
{\scriptsize
\begin{longtable}{p{4.2cm}p{4.2cm}p{6.4cm}}\toprule
Check & Key value & Accepted range \\\midrule\endhead
Clearance & 0.18 mm & 0.06--0.375 mm \\
Blank die & 100.0 mm & 99.95--100.05 mm \\
Blank punch & 99.64 mm & 99.25--99.88 mm \\
Pierce punch & 40.0 mm & 39.95--40.06 mm \\
Pierce die & 40.36 mm & 40.12--40.75 mm \\
Blanking force & 224.3 kN & 184--322 kN \\
Piercing force & 89.7 kN & 74--129 kN \\
Total cutting force & 314 kN & 259--450 kN \\
Press capacity & 400 kN & $\ge$ the model's own total cutting force \\
\bottomrule\end{longtable}}
\paragraph{Critical errors.} a failed check on the total cutting force or the pierce die; no usable number block.
\paragraph{Key points.}
\begin{enumerate}\itemsep0pt
\item Blanking: the die carries the part size (die 100.00 mm) and the clearance is taken off the punch; piercing: the punch carries the hole size (punch 40.00 mm) and the clearance is added to the die, because the burnished edge of a blank is sized by the die and the hole by the punch.
\item Clearance per side of about 5--10 \% of $t$ for soft mild steel (about 0.15--0.3 mm): too small gives secondary shear (double burnish), higher cutting work and rapid tool wear or edge chipping; too large gives large rollover, a large burr, a steep rough fracture zone and dishing of the washer (flatness problem).
\item Cut edge shows rollover, burnish (shear) band, fracture zone and burr; the burr grows as punch and die edges dull (punches wear faster than dies), so burr height is monitored (typically kept below about 10 \% of $t$) and the tools are resharpened, with lubrication to reduce galling and stripping force; punch and die are aligned so that the clearance is uniform around the contour.
\item Peak force can be cut by shear on the tool faces (shear on the die for blanking so the washer stays flat, on the punch for piercing), roughly 30--40 \% with full shear, or by stepping the piercing punch about one thickness so the peaks do not coincide (peak then about the blanking force alone); total work is unchanged, so a mechanical press needs enough flywheel energy, and dulling tools raise the force, so a margin is still needed.
\end{enumerate}